\documentclass[10pt,letterpaper]{article}
\usepackage[letterpaper,textwidth=6.35in,textheight=9.25in,centering]{geometry}
\usepackage[T1]{fontenc}
\usepackage{newtxtext,newtxmath}
\usepackage{amsmath,booktabs,algorithm,algpseudocode,graphicx,microtype}
\usepackage[numbers,square,sort&compress]{natbib}
\usepackage[font=small,labelfont=bf,skip=3pt]{caption}
\usepackage{titlesec,xurl,tikz}
\usetikzlibrary{arrows.meta,positioning}
\usepackage[hidelinks,pdftitle={Active Tool Discovery and Retrieval for LLM Agents: From Relevance to Execution},pdfauthor={Mohammad Asadolahi, Amirfarhad Farhadi, Azadeh Zamanifar, Touraj BaniRostam, Samira Talebi}]{hyperref}
\titlespacing*{\section}{0pt}{9pt plus 2pt}{3pt}
\titlespacing*{\subsection}{0pt}{6pt plus 1pt}{2pt}
\titlespacing*{\paragraph}{0pt}{3pt}{.6em}
\titleformat{\section}{\large\bfseries}{\thesection}{.65em}{}
\titleformat{\subsection}{\normalsize\bfseries}{\thesubsection}{.65em}{}
\titleformat{\paragraph}[runin]{\normalsize\bfseries}{}{0pt}{}

\definecolor{controlblue}{RGB}{31,75,115}
\definecolor{mutedgray}{RGB}{128,136,145}
\newcommand{\AtN}{49}
\newcommand{\CMbriaOnly}{0}
\newcommand{\CMhi}{62.9}
\newcommand{\CMlo}{40.9}
\newcommand{\CMoff}{39}
\newcommand{\CMoffOnly}{0}
\newcommand{\CMpct}{52.0}
\newcommand{\CMsucc}{39}
\newcommand{\CMvis}{57}
\newcommand{\CXbriaOnly}{0}
\newcommand{\CXhi}{85.3}
\newcommand{\CXlo}{66.7}
\newcommand{\CXnewN}{50}
\newcommand{\CXoff}{61}
\newcommand{\CXoffOnly}{3}
\newcommand{\CXpct}{77.3}
\newcommand{\CXreusedN}{25}
\newcommand{\CXsucc}{58}
\newcommand{\CXvis}{65}
\newcommand{\DrawCurveG}{\draw[controlblue,line width=1.1pt] plot coordinates {(1,0.0) (2,0.0) (3,0.0) (4,1.0) (5,6.2) (6,13.5) (7,26.0) (8,38.5) (9,46.9) (10,54.2) (11,63.5) (12,67.7) (13,69.8) (14,70.8) (15,72.9) (16,72.9) (17,75.0) (18,76.0) (19,76.0) (20,76.0)};}
\newcommand{\DrawLadder}{\fill[mutedgray!55] (0,-0.33) rectangle (26.64,0.33);
\node[anchor=east,font=\footnotesize] at (-1,0) {Free-form request};
\node[anchor=west,font=\footnotesize] at (27.64,0) {0.266};
\fill[mutedgray!55] (0,-1.33) rectangle (26.01,-0.67);
\node[anchor=east,font=\footnotesize] at (-1,-1) {Unmet-input inference};
\node[anchor=west,font=\footnotesize] at (27.01,-1) {0.260};
\fill[mutedgray!55] (0,-2.33) rectangle (28.25,-1.67);
\node[anchor=east,font=\footnotesize] at (-1,-2) {Frontier-exposed discretionary choice};
\node[anchor=west,font=\footnotesize] at (29.25,-2) {0.283};
\fill[mutedgray!55] (0,-3.33) rectangle (30.71,-2.67);
\node[anchor=east,font=\footnotesize] at (-1,-3) {Soft frontier guidance};
\node[anchor=west,font=\footnotesize] at (31.71,-3) {0.307};
\fill[mutedgray!55] (0,-4.33) rectangle (53.81,-3.67);
\node[anchor=east,font=\footnotesize] at (-1,-4) {Explicit frontier instruction};
\node[anchor=west,font=\footnotesize] at (54.81,-4) {0.538};
\fill[controlblue] (0,-5.33) rectangle (69.07,-4.67);
\node[anchor=east,font=\footnotesize] at (-1,-5) {Execution-grounded controller};
\node[anchor=west,font=\footnotesize] at (70.07,-5) {0.691};
\draw[mutedgray!45,line width=.3pt] (0,0.6)--(0,-5.6); \node[below,font=\footnotesize] at (0,-5.6) {0};
\draw[mutedgray!45,line width=.3pt] (25,0.6)--(25,-5.6); \node[below,font=\footnotesize] at (25,-5.6) {0.25};
\draw[mutedgray!45,line width=.3pt] (50,0.6)--(50,-5.6); \node[below,font=\footnotesize] at (50,-5.6) {0.5};
\draw[mutedgray!45,line width=.3pt] (75,0.6)--(75,-5.6); \node[below,font=\footnotesize] at (75,-5.6) {0.75};
\node[anchor=north,font=\footnotesize] at (37.5,-6.6) {One-step route gain of the retrieval target (task-equal mean)};}
\newcommand{\GBsucc}{65}
\newcommand{\GMc}{40.26}
\newcommand{\GN}{96}
\newcommand{\GOsucc}{66}
\newcommand{\GRt}{11.53}
\newcommand{\GTc}{15.59}
\newcommand{\GVsucc}{74}
\newcommand{\GbriaOnly}{0}
\newcommand{\GmBria}{39}
\newcommand{\GmMc}{46.53}
\newcommand{\GmOff}{40}
\newcommand{\GmTc}{16.12}
\newcommand{\GmVis}{66}
\newcommand{\GoffOnly}{1}
\newcommand{\MBxBs}{12}
\newcommand{\MBxBsHi}{25.9}
\newcommand{\MBxBsLo}{9.4}
\newcommand{\MBxBsPct}{16.0}
\newcommand{\MBxMc}{24.7}
\newcommand{\MBxOff}{13}
\newcommand{\MBxOffHi}{27.4}
\newcommand{\MBxOffLo}{10.4}
\newcommand{\MBxOffPct}{17.3}
\newcommand{\MBxRetries}{9}
\newcommand{\MBxRps}{142.4}
\newcommand{\MBxUnsc}{25}
\newcommand{\MTxBs}{51}
\newcommand{\MTxBsHi}{77.5}
\newcommand{\MTxBsLo}{56.8}
\newcommand{\MTxBsPct}{68.0}
\newcommand{\MTxMc}{38.2}
\newcommand{\MTxOff}{53}
\newcommand{\MTxOffHi}{79.8}
\newcommand{\MTxOffLo}{59.6}
\newcommand{\MTxOffPct}{70.7}
\newcommand{\MTxRps}{54.0}
\newcommand{\NoOvhi}{62.9}
\newcommand{\NoOvlo}{40.9}
\newcommand{\NoOvpct}{52.0}
\newcommand{\NoOvsucc}{39}
\newcommand{\PrTxBxBd}{52.0}
\newcommand{\PrTxBxBhi}{65.3}
\newcommand{\PrTxBxBlo}{37.3}
\newcommand{\PrTxBxBp}{2.8\times10^{-9}}
\newcommand{\PrTxBxOd}{53.3}
\newcommand{\PrTxBxOg}{45}
\newcommand{\PrTxBxOhi}{66.7}
\newcommand{\PrTxBxOl}{5}
\newcommand{\PrTxBxOlo}{38.7}
\newcommand{\PrTxBxOp}{4.2\times10^{-9}}
\newcommand{\PvCMbefore}{0}
\newcommand{\PvCMcompBwd}{57}
\newcommand{\PvCMcompPlan}{0}
\newcommand{\PvCMmed}{8}
\newcommand{\PvCMrecon}{57}
\newcommand{\PvCMtwenty}{57}
\newcommand{\PvCXbefore}{0}
\newcommand{\PvCXcompBwd}{58}
\newcommand{\PvCXcompPlan}{4}
\newcommand{\PvCXrecon}{62}
\newcommand{\PvCXtwenty}{62}
\newcommand{\PvGbwdShare}{64}
\newcommand{\PvGcompBwd}{70}
\newcommand{\PvGfwdShare}{14}
\newcommand{\PvGmed}{8}
\newcommand{\PvGrecon}{73}
\newcommand{\PvGtaskShare}{21}
\newcommand{\PvGtwenty}{73}
\newcommand{\PvRMbefore}{0}
\newcommand{\PvRMcompBwd}{50}
\newcommand{\PvRMcompPlan}{1}
\newcommand{\PvRMrecon}{51}
\newcommand{\PvRMtwenty}{51}
\newcommand{\RMbriaOnly}{1}
\newcommand{\RMhi}{55.3}
\newcommand{\RMlo}{33.3}
\newcommand{\RMoff}{32}
\newcommand{\RMoffOnly}{0}
\newcommand{\RMpct}{44.0}
\newcommand{\RMsucc}{33}
\newcommand{\RMvis}{51}
\newcommand{\PoolN}{146}
\newcommand{\PoolShared}{25}
\newcommand{\PoolExtraN}{71}
\newcommand{\PoolOff}{103}
\newcommand{\PoolOffPct}{70.5}
\newcommand{\PoolOffLo}{62.7}
\newcommand{\PoolOffHi}{77.3}
\newcommand{\PoolVis}{117}
\newcommand{\PoolVisPct}{80.1}
\newcommand{\PoolBranchEps}{\the\numexpr3*75+\GN\relax}
\newcommand{\PoolSharedRecon}{\the\numexpr\PvCMrecon+\PvRMrecon+\PvCXrecon\relax}
\newcommand{\PoolAgOff}{\the\numexpr\CMoff+\RMoff+\CXoff+\GOsucc\relax}
\newcommand{\PoolAgBs}{\the\numexpr\CMsucc+\RMsucc+\CXsucc+\GBsucc\relax}
\newcommand{\PoolAgOffOnly}{\the\numexpr\CMoffOnly+\RMoffOnly+\CXoffOnly+\GoffOnly\relax}
\newcommand{\PoolAgBsOnly}{\the\numexpr\CMbriaOnly+\RMbriaOnly+\CXbriaOnly+\GbriaOnly\relax}
\newcommand{\PoolSharedBefore}{\the\numexpr\PvCMbefore+\PvRMbefore+\PvCXbefore\relax}
\newcommand{\PoolSharedBwd}{\the\numexpr\PvCMcompBwd+\PvRMcompBwd+\PvCXcompBwd\relax}
\newcommand{\PoolSharedPlan}{\the\numexpr\PvCMcompPlan+\PvRMcompPlan+\PvCXcompPlan\relax}
\newcommand{\PoolSharedTwenty}{\the\numexpr\PvCMtwenty+\PvRMtwenty+\PvCXtwenty\relax}
\newcommand{\PoolSharedVis}{\the\numexpr\CMvis+\RMvis+\CXvis\relax}
\title{Active Tool Discovery and Retrieval for LLM Agents:\\From Relevance to Execution}
\author{%
  \begin{minipage}{0.97\textwidth}
    \centering
    {\large Mohammad Asadolahi\textsuperscript{1}, Amirfarhad Farhadi\textsuperscript{2},
    Azadeh Zamanifar\textsuperscript{3}\\
    Touraj BaniRostam\textsuperscript{4}, Samira Talebi\textsuperscript{5}}\\[0.65em]
    {\small
    \textsuperscript{1}Department of Computer Science and Engineering, University of North Texas, TX, USA.\\
    \nolinkurl{MohammadAsadolahi@my.unt.edu}\\[0.25em]
    \textsuperscript{2}School of Computer Engineering, Iran University of Science and Technology, Tehran, Iran.\\
    \nolinkurl{am_farhadi@mail.iust.ac.ir}\\[0.25em]
    \textsuperscript{3}Department of Computer Engineering, SR.C, Islamic Azad University, Tehran, Iran.\\
    \nolinkurl{azamanifar@iau.ac.ir}\\[0.25em]
    \textsuperscript{4}Department of Master of Computer Science in Applied Artificial Intelligence,\\
    University of Niagara Falls, Canada\\
    \nolinkurl{touraj.banirostam@unfc.ca}\\[0.25em]
    \textsuperscript{5}Department of Computer Science, University of Cincinnati, OH, USA.\\
    \nolinkurl{talebisa@mail.uc.edu}}
  \end{minipage}%
}\date{}
\begin{document}\maketitle 
\begin{abstract}
LLM agents discover tools in large catalogs such as Model Context Protocol (MCP) servers and Agent Skills, where capabilities required for execution may be semantically distant from the task description. We study active tool discovery as an acquisition-control problem, separating what capability to acquire (target selection) from how to express its retrieval query (query rendering). We identify the \textbf{Prerequisite Exposure--Selection Gap}, a failure mode in which exposing execution prerequisites to an LLM does not reliably translate into prerequisite-grounded acquisition decisions. When an LLM is shown the inferred frontier of unmet prerequisites but retains discretion over target selection, it selects an on-frontier capability in no more than 20\% of decisions across the evaluated model families and reasoning-effort settings. Explicit prerequisite instruction raises on-frontier selection to 77\% in the main policy ladder, revealing a distinction between the availability of execution requirements and their role in governing acquisition. Motivated by this finding, we formulate \textbf{Execution-Grounded Capability Acquisition (EGCA)}, the principle that evolving execution dependencies should govern which capability an agent acquires as execution proceeds. We instantiate this principle in \emph{ToolDerive}, which, when typed execution stalls, reasons backward from the goal to an unmet input requirement and retrieves its producer before the tool is known, without relying on a precompiled tool dependency graph. The advantage of execution-derived targets holds both at a fixed state, where they recover more missing reference-route tools than matched alternatives under identical query rendering, and in end-to-end task completion. In a prespecified intervention, moving target selection from a prerequisite-informed discretionary writer to the dependency model raises PlanBench-XL task completion from 8.3\% to 56.7\%. In full-system evaluations under a 20-retrieval cap and the official scorer, ToolDerive solves \MTxOffPct\% of tasks versus \MBxOffPct\% for BRIA and 13.3\% for MCP-Zero. On MCP-Atlas, it reaches 79.7\% mean claim coverage versus 40.1\% for BRIA and 54.7\% for MCP-Zero.
\end{abstract}

\section{Introduction}\label{sec:introduction}
A tool can be relevant to a task yet unusable: a refund-status tool may require a return-request identifier whose producer the task never names. Task-text retrieval can therefore surface the consumer without the intermediate capability needed to execute it properly. Prior work documents related limits of semantic matching, including retrieval completeness, tool dependencies and retrieval difficulty~\citep{colt2024,graphragtool2025,toolret2025}. PlanBench-XL~\citep{planbenchxl2026} is a long-horizon retail benchmark with 1,665 tools and noisy look-alikes. On PlanBench-XL initial task-text retrieval exposes no complete reference route in any of the \PoolN{} tasks we evaluated, whereas active discovery exposes complete routes in \PoolVis{} of them (\PoolVisPct\%). Discovery must acquire capabilities as execution dependencies emerge, not merely retrieve tools related to the request.

\textbf{Does exposing execution prerequisites to an LLM agent reliably govern its acquisition decisions?} This question distinguishes access to dependency information from its actual influence on agent behavior. We investigate this distinction in active tool discovery under partial tool visibility, separating what capability to acquire (target selection) from how to express its retrieval query (query rendering). Our findings motivate a broader architectural question: who should control capability acquisition?
Under partial visibility, the next retrieval target could be determined by task relevance, a model-generated request, or the requirements exposed by execution. We investigate this question through Execution-Grounded Capability Acquisition, in which an evolving execution-dependency model determines which capability should be retrieved next. Separating \emph{what} to acquire (target selection) from \emph{how} to express it (query rendering) makes this decision independently testable at a fixed interpreted state. The principle connects backward service composition and requirement-driven discovery~\citep{vaculin2009,sdc2016} with execution-informed discovery in LLM agents~\citep{mcpzero2025,naviagent2026,sing2026,hyperagent2026,bria2026}.

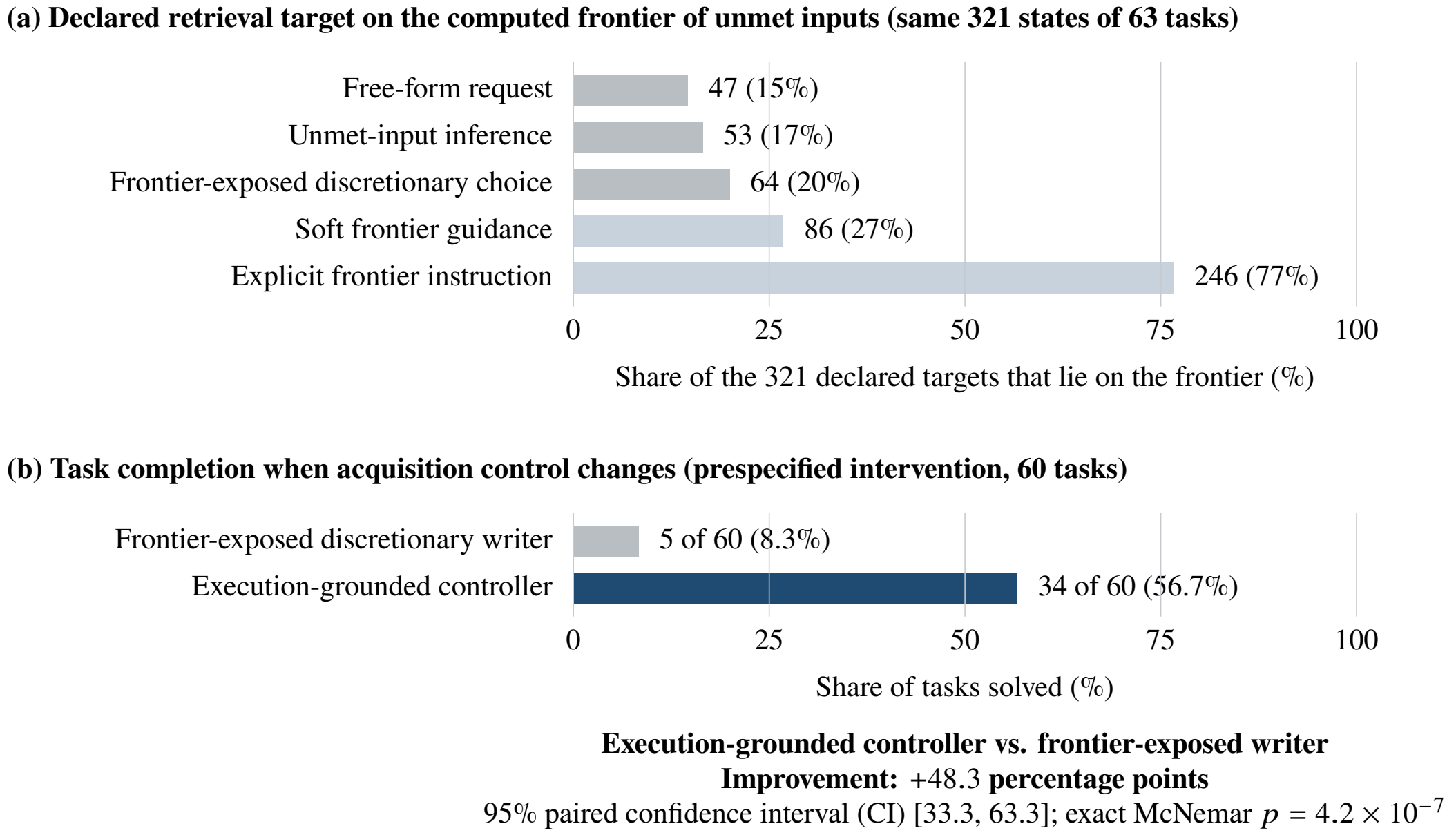
\begin{figure}[t]\centering
\begin{tikzpicture}[x=0.075cm,y=0.45cm]
\node[anchor=west,font=\footnotesize\bfseries] at (-74,1.5) {(a) Declared retrieval target on the computed frontier of unmet inputs (same 321 states of 63 tasks)};
\fill[mutedgray!55] (0,-0.33) rectangle (14.64,0.33);
\node[anchor=east,font=\footnotesize] at (-1,0) {Free-form request};
\node[anchor=west,font=\footnotesize] at (15.64,0) {47 (15\%)};
\fill[mutedgray!55] (0,-1.33) rectangle (16.51,-0.67);
\node[anchor=east,font=\footnotesize] at (-1,-1) {Unmet-input inference};
\node[anchor=west,font=\footnotesize] at (17.51,-1) {53 (17\%)};
\fill[mutedgray!55] (0,-2.33) rectangle (19.94,-1.67);
\node[anchor=east,font=\footnotesize] at (-1,-2) {Frontier-exposed discretionary choice};
\node[anchor=west,font=\footnotesize] at (20.94,-2) {64 (20\%)};
\fill[controlblue!25] (0,-3.33) rectangle (26.79,-2.67);
\node[anchor=east,font=\footnotesize] at (-1,-3) {Soft frontier guidance};
\node[anchor=west,font=\footnotesize] at (27.79,-3) {86 (27\%)};
\fill[controlblue!25] (0,-4.33) rectangle (76.64,-3.67);
\node[anchor=east,font=\footnotesize] at (-1,-4) {Explicit frontier instruction};
\node[anchor=west,font=\footnotesize] at (77.64,-4) {246 (77\%)};
\foreach \x in {0,25,50,75,100}{\draw[mutedgray!45,line width=.3pt] (\x,0.6)--(\x,-4.6); \node[below,font=\footnotesize] at (\x,-4.6) {\x};}
\node[anchor=north,font=\footnotesize] at (50,-5.6) {Share of the 321 declared targets that lie on the frontier (\%)};
\node[anchor=west,font=\footnotesize\bfseries] at (-74,-8.10) {(b) Task completion when acquisition control changes (prespecified intervention, 60 tasks)};
\fill[mutedgray!55] (0,-9.93) rectangle (8.33,-9.27);
\node[anchor=east,font=\footnotesize] at (-1,-9.60) {Frontier-exposed discretionary writer};
\node[anchor=west,font=\footnotesize] at (9.33,-9.60) {5 of 60 (8.3\%)};
\fill[controlblue] (0,-10.93) rectangle (56.67,-10.27);
\node[anchor=east,font=\footnotesize] at (-1,-10.60) {Execution-grounded controller};
\node[anchor=west,font=\footnotesize] at (57.67,-10.60) {34 of 60 (56.7\%)};
\foreach \x in {0,25,50,75,100}{\draw[mutedgray!45,line width=.3pt] (\x,-9.00)--(\x,-11.20); \node[below,font=\footnotesize] at (\x,-11.20) {\x};}
\node[anchor=north,font=\footnotesize] at (50,-12.20) {Share of tasks solved (\%)};
\node[anchor=north,font=\footnotesize,align=center] at (50,-13.40) {\textbf{Execution-grounded controller vs. frontier-exposed writer}\\\textbf{Improvement: $+48.3$ percentage points}\\95\% paired confidence interval (CI) [33.3, 63.3]; exact McNemar $p=4.2\times10^{-7}$};
\end{tikzpicture}
\caption{Acquisition control and end-to-end performance. (a) Measured on-frontier target selection by writer policies at the same 321 states. Writer-policy adherence is measured against the execution frontier defined in Section~\ref{sec:target_decision}. (b) Prespecified end-to-end intervention on the same 60 tasks under the official scorer (Section~\ref{sec:keytest}; the supplementary no-exposure control is reported in Appendix~\ref{app:reproducibility}). Execution, rendering and accounting rules are shared across arms and the acquisition-target selection policy varies.}
\label{fig:first}
\end{figure}

\textbf{Prerequisite exposure is not selection.} We identify the \emph{Prerequisite Exposure--Selection Gap}: showing an unconstrained writer an inferred unmet-input frontier is insufficient to make its retrieval target follow it. Across 321 decisions from 63 PlanBench-XL tasks, a writer shown the frontier still declares an off-frontier target in 80.1\% of states. In contrast, explicit prerequisite direction raises adherence to 77\% (Figure~\ref{fig:first}a). The gap persists under every model and effort setting tested (Section~\ref{sec:mechanistic_results}).

\textbf{Does execution-derived targeting improve retrieval?} At a fixed interpreted state, retriever and query template, substituting the inferred target increases task-equal one-step route gain by 0.139 with 95\% CI [0.0905,0.1921], over matched alternative targets, isolating the effect of acquisition-target selection under identical query rendering (Section~\ref{sec:mechanistic_results}). Complementary controls establish the importance of execution-state alignment and show that the retrieval advantage persists when the number of newly surfaced documents is held constant (Section~\ref{sec:alignment}).

\textbf{ToolDerive.} ToolDerive builds a task-local dependency model from observed interfaces and accepted values. When typed execution stalls, it regresses from the goal to an unmet input kind and retrieves its producer before the tool is known. Retrieved interfaces and execution feedback update the model. ToolDerive assigns acquisition control to an evolving execution-dependency model for dependency-intensive tasks, while retaining model-directed exploration for general tool-use settings and LLM-based semantic interpretation and recovery, without a precompiled catalog-wide dependency graph.

\textbf{End-to-end evidence.} Transferring acquisition-target selection from a prerequisite-informed discretionary writer to the execution-dependency model increases task completion from 5 to 34 of 60 tasks under identical execution, rendering and accounting rules (Figure~\ref{fig:first}b; Section~\ref{sec:keytest}). In a separate shared-harness comparison on BRIA's 75-task cohort, ToolDerive solves \MTxOff{} tasks (\MTxOffPct\%) versus \MBxOff{} (\MBxOffPct\%) for BRIA's official implementation and 13.3\% for MCP-Zero (Section~\ref{sec:system_benchmarks}); across all \PoolN{} PlanBench-XL tasks evaluated it solves \PoolOff{} (\PoolOffPct\%; Section~\ref{sec:fresh}). On MCP-Atlas, it reaches 79.7\% mean claim coverage versus 40.1\% for BRIA and 54.7\% for MCP-Zero (Section~\ref{sec:atlas}).

\textbf{Contributions.} (1) We identify and quantify the Prerequisite Exposure--Selection Gap, demonstrating its persistence across two model families and all reasoning-effort settings. (2) Motivated by this finding, we formulate Execution-Grounded Capability Acquisition (EGCA), separating acquisition-target selection from query rendering and introducing ToolDerive, which constructs a task-local dependency model online to acquire unseen producers. (3) Through fixed-state retrieval interventions and a prespecified end-to-end intervention, we establish the empirical contribution of acquisition-target selection under controlled conditions. (4) We demonstrate end-to-end effectiveness on PlanBench-XL and MCP-Atlas against official baseline implementations, together with architectural portability across different LLM model families.

\section{Active discovery as a control problem}\label{sec:problem_method}

\subsection{Partial visibility and incomplete derivations}\label{sec:problem_formulation}

When an agent can access only part of a tool catalog, it must execute using the tools already surfaced and retrieve additional capabilities when they are needed. For task $x$, catalog $\mathcal D$, and surfaced set $D_t\subseteq\mathcal D$, retrieval with query $q_t$ returns $\mathcal R_k(q_t)$ and updates $D_{t+1}=D_t\cup\mathcal R_k(q_t)$. Because unseen interfaces are unknown and retrieval is budgeted, the acquisition target can be specified as a required capability independently of the tool that implements it.

For typed tasks, we represent the agent state at time $t$ as $s_t=(x,g,V_t,D_t,H_t,B_t,G_t)$, where $x$ denotes the task, $g$ is the inferred goal kind, $V_t$ contains the accepted values, $D_t$ is the set of surfaced tools, $H_t$ records the interaction history, $B_t$ represents the remaining budgets, and $G_t$ is the current dependency model. Each observed interface $u$ is represented as $I(u)\to O(u)$, where $I(u)$ denotes its required input kinds and $O(u)$ its output kind. These are expressed as task-local semantic labels rather than a standard ontology. A complete derivation of $g$ recursively supplies every required input from a held value or a usable observed producer, terminating at held values or producers with no required inputs. An incomplete derivation leaves unresolved input kinds as leaves without presupposing the existence or identity of their producers. Execution and validation refine the structural dependency model $G_t$ based on observed outcomes.

\begin{figure}[!htbp]
\centering
\includegraphics[width=\linewidth]{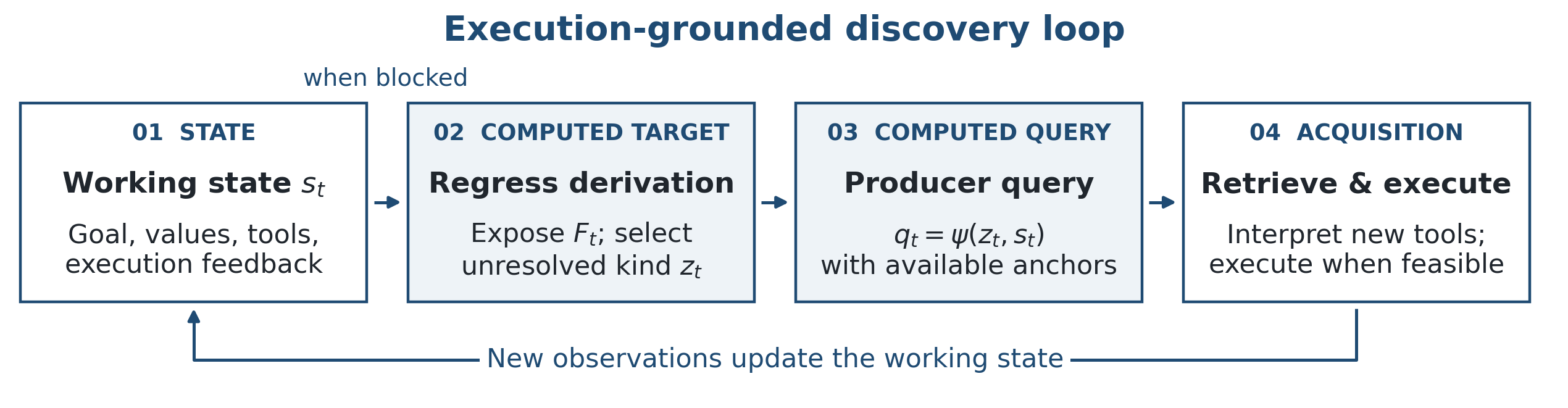}
\caption{ToolDerive's feedback loop: on a typed stall, the controller regresses to an eligible unmet kind, constructs a producer query, and updates the dependency model from retrieved interfaces and execution feedback. The language model interprets interfaces and supports recovery; the controller selects the target and query.}
\label{fig:acquisition}
\end{figure}

When typed execution stalls, the controller regresses from $g$ through an incomplete derivation $P_t$. Its unresolved leaves $\mathcal U(P_t)$, after filtering and ordering according to the retry and usability rules, form the eligible frontier $F_t$ (Section~\ref{sec:toolderive}). Each leaf identifies an output kind whose producer may need to be retrieved, rather than a specific tool. Newly retrieved interfaces and execution outcomes update the agent state, after which the controller recomputes the frontier (Figure~\ref{fig:acquisition}).

\subsection{Target versus rendering}\label{sec:target_decision}

Task-text retrieval ranks tools according to their similarity to the task description. A discretionary acquisition writer proposes a retrieval target based on the task and current execution context, whereas execution-grounded control selects a target from the currently unresolved requirements. These approaches differ in what determines the retrieval target, not in whether selection is implemented by a language model or by program logic.

Let $z_t$ denote the output kind sought, independently of the identity of the tool that may produce it. A producer query can be decomposed into target selection $\pi$ and query rendering $\psi$:
\begin{equation}
q_t=\psi(z_t,s_t),\qquad z_t=\pi(s_t).
\label{eq:target_query}
\end{equation}
The selector determines which capability to seek, whereas the renderer determines how to express that target as a retrieval query. Exposing $F_t$ to a writer does not require its declared target $\hat z_W(s_t)$ to belong to that frontier. When backward retrieval is permitted and $F_t\ne\varnothing$, ToolDerive's backward-acquisition controller selects the first eligible requirement, $z_t=\operatorname{first}(F_t)$, directly from the execution frontier. It then attempts alias repair against known kinds. If the requirement remains unresolved, the controller constructs a producer query using $\psi_{\mathrm{TD}}$, as described in Section~\ref{sec:toolderive}. Sections~\ref{sec:mechanistic_results}--\ref{sec:end_to_end} evaluate whether this allocation of acquisition control improves retrieval and end-to-end task completion.

Holding the interpreted state, retriever, and renderer fixed isolates the effect of target selection.

\textbf{Execution-Grounded Capability Acquisition (EGCA).}
Beyond initial relevance-based retrieval, capability acquisition should be governed by evolving execution dependencies, independently of query rendering. EGCA specifies what governs acquisition rather than prescribing a particular implementation of the selection mechanism. ToolDerive realizes this principle by selecting eligible unresolved input kinds from incomplete task-local derivations.

\textbf{Prerequisite Exposure--Selection Gap.}
For a writer $W$, exposure occurs when it receives the current state
$s_t$ and inferred frontier $F_t$. Selection refers to the target it
actually declares, denoted by $\hat z_W(s_t)$. For a set of evaluated
states $\mathcal S$, we define the gap as
\[
\mathrm{Gap}(W)=|\mathcal S|^{-1}
\sum_{s_t\in\mathcal S}
\mathbf{1}\{\hat z_W(s_t)\notin F_t\},
\]
where membership is evaluated after label normalization. The gap quantifies the discrepancy between the execution prerequisites exposed to the writer and the acquisition targets it declares. Frontier adherence characterizes acquisition behavior, while controlled retrieval and end-to-end interventions establish the empirical consequences of acquisition-target selection (Sections~\ref{sec:mechanistic_results}--\ref{sec:producer_validation} and~\ref{sec:keytest}).

\section{ToolDerive}\label{sec:toolderive}
ToolDerive maintains a task-specific dependency model based on the observed tool interfaces and execution outcomes. When the available tools cannot satisfy the requirements of the current task, the controller examines an incomplete derivation to identify an unmet output kind. It then searches for a tool capable of producing that kind, without requiring the identity of the tool to be known in advance.

\textbf{Semantic interpretation and structural control.} The language model is responsible for interpreting the task and the interfaces of retrieved tools. It identifies the goal and initial values, extracts the required and optional input kinds and the main output kind from each interface, and assists with semantic alias resolution and recovery. It also identifies explicit warnings that may indicate unreliable tool behavior (Appendix~\ref{app:prompts}).

The controller maintains the structural dependency model using the interpreted interfaces and execution feedback. It tracks tool signatures, accepted values, and tool usability, updating these records when execution produces failures, refusals, or suspect outputs. When an available step can be executed, the controller proceeds with execution. When execution is blocked by an unmet requirement, its backward-acquisition branch selects the required output kind and constructs a producer query. This selection is performed by the controller rather than by a generative acquisition writer.

\begin{figure}[htbp]
\centering
\includegraphics[width=0.90\linewidth]{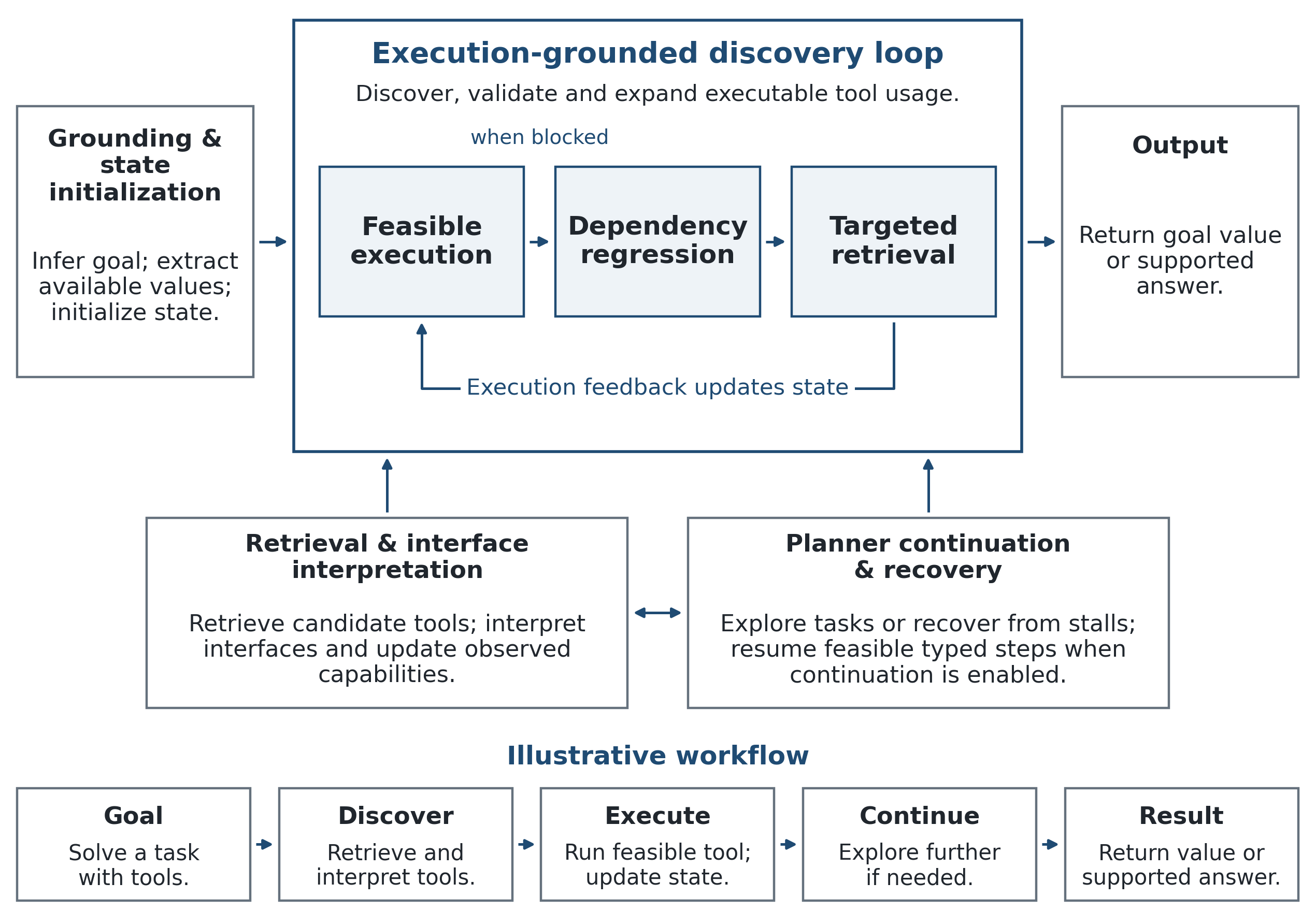}
\caption{ToolDerive combines semantic interface interpretation, typed backward acquisition and planner-based recovery. Feasible execution takes priority; on a typed stall, regression identifies an unresolved output kind for producer retrieval. Optional planner continuation carries typed state into planner recovery.}
\label{fig:overview}
\end{figure}

Figure~\ref{fig:overview} presents the full ToolDerive architecture. Figure~\ref{fig:acquisition} details the acquisition feedback loop, and Algorithm~\ref{alg:toolderive} specifies the discovery--execution procedure. Appendix~\ref{app:continuation} describes the optional state-preserving planner-recovery extension.

\paragraph{Execution before acquisition.} The controller first attempts to execute an available feasible step. It may also make a limited forward call to a producer identified as needed from the current state. If these actions do not advance the task, the controller traces the goal backward through an incomplete derivation. The unresolved input kinds identified during this process become candidates for backward acquisition.

\paragraph{Deriving the acquisition target.}
Backward regression produces the unresolved leaves $\mathcal{U}(P_t)$ of the selected incomplete derivation $P_t$ (Section~\ref{sec:problem_formulation}). The controller removes leaves that are ineligible under the retry and tool-usability rules. Let $A_t$ denote the kinds that are already held or currently derivable. For each remaining candidate $z$, the controller computes its similarity to the closest available kind:
\[
c_t(z)=\max_{h\in A_t}\operatorname{sim}(h,z),
\]
with $c_t(z)=0$ when $A_t$ is empty. The remaining candidates are ordered by these scores to form the eligible frontier $F_t$. If the retrieval budget permits another backward query after accounting for the planner reserve, the controller selects the first element of the frontier, $z_t=\operatorname{first}(F_t)$. It then attempts alias repair against known kinds. If the requirement remains unresolved, the controller issues a producer query for $z_t$. This procedure identifies the required output kind without enumerating candidate tools.

\paragraph{Execution-conditioned producer queries.} The first query seeks a tool that takes up to two available or currently derivable anchor kinds and returns $z_t$. The anchor set is
\begin{equation}L_t=\operatorname{Top}_{\leq2}(A_t;h\mapsto\operatorname{sim}(h,z_t)),\label{eq:anchors}\end{equation}
rendered as \texttt{tool that takes [anchors] and returns [target]}; omit the input clause if no anchors exist. Execution dependencies, together with retry and usability rules, determine target eligibility; semantic similarity orders eligible requirements and selects query anchors. For example, if an order ID is held but a return-request ID is needed, the query seeks a producer of the latter that takes the former; its output may enable the refund-status call.

\paragraph{Acquisition and execution feedback.} After the initial producer query, subsequent backward queries are constructed using the target kind or parameter descriptions from the consumer tool. Each producer query counts against a bounded retry limit for its target kind. The implementation allows at most two producer queries per kind (Appendix~\ref{app:hyper}). Retrieved interfaces, resolved aliases, and accepted execution values are incorporated into the dependency model. If backward acquisition does not resolve the current requirement, bounded forward acquisition and exploration provide alternative recovery mechanisms. The controller then recomputes the unresolved requirements using the updated state. 

\paragraph{Acquisition scope.} Execution-grounded acquisition governs dependency-intensive chain tasks, while model-directed exploration supports general tool-use tasks. All 75 PlanBench-XL episodes in the principal comparison activate typed acquisition. Recovery mechanisms and implementation details are documented in Appendices~\ref{app:reproducibility} and~\ref{app:prompts}.

\begin{algorithm}[htbp]
\caption{ToolDerive --- Execution-Grounded Capability Acquisition}\label{alg:toolderive}
\small\begin{algorithmic}[1]
\algtext*{EndIf}\algtext*{EndWhile}
\Require Task $x$, retriever $\mathcal R_k$, interaction budgets
\State Ground $x$; initialize $s$; select task mode
\If{typed chain mode}
 \State Bounded initial forward discovery
 \While{typed budget permits and task unresolved}
  \If{feasible step or bounded needed early call exists}
   \State Execute, update $s$, \textbf{continue}
  \EndIf
  \State Regress from the goal to a preferred incomplete derivation
  \State Filter and order unresolved leaf kinds to form the eligible frontier $F$
  \If{$F\ne\varnothing$ and backward retrieval permitted}
   \State $z\gets\operatorname{first}(F)$; try resolving against known labels
   \State If unresolved, retrieve $\psi(z,s)$; update $s$ and retry status
  \Else
   \State Apply bounded recovery or \textbf{break} if none applies
  \EndIf
 \EndWhile
\EndIf
\While{planner budget permits and task unresolved}
 \State $b\gets\Call{Planner}{x,H,D}$
 \State Dispatch $b$; update history
\EndWhile
\State \Return held goal value if available, otherwise supported answer
\end{algorithmic}\end{algorithm}

\section{Experimental design}\label{sec:experiments}\label{sec:experimental_setup}
We evaluate ToolDerive using two complementary approaches. Fixed-state interventions examine how acquisition-target selection affects retrieval, while end-to-end experiments measure whether these retrieval differences translate into improved task completion.

\paragraph{Benchmarks and cohorts.}
PlanBench-XL~\citep{planbenchxl2026} consists of long-horizon retail tasks involving noisy sibling tools. For the shared-harness comparison, we use the fixed PlanBench-XL task cohort distributed with the BRIA release~\citep{briacode2026}. We additionally evaluate a same-catalog cohort of \GN{} tasks, of which \PoolShared{} overlap with the BRIA evaluation cohort and \PoolExtraN{} extend the evaluation beyond it. The union of the two cohorts contains \PoolN{} distinct tasks (Section~\ref{sec:fresh}). MCP-Atlas~\citep{mcpatlas2026} evaluates tool use across real MCP servers. Our evaluation uses the validated local-sandbox subset described in Section~\ref{sec:atlas} and Appendix~\ref{app:atlas}.

\paragraph{Shared-harness comparison.} We compare ToolDerive without planner continuation with the authors' released BRIA implementation~\citep{bria2026,briacode2026} on the same fixed PlanBench-XL evaluation cohort. Both methods are evaluated on newly generated episodes. They use gpt-6-luna at maximum reasoning effort and share the same retriever, tool pool, scoring procedures, and retrieval and tool-call limits. Neither method receives the domain overview. We retain each method's native controller and prompts to preserve its original implementation. In addition to task success, we report the number of logical retrieval requests made by each method.

\paragraph{ToolDerive runs.}
The principal evaluation uses gpt-6-luna at maximum effort, with code and prompts held fixed. Retrieval uses Qwen3-Embedding-0.6B~\citep{qwenembed2025} to rank a corpus of 1,761 documents by cosine similarity, comprising 1,665 PlanBench-XL tools and 96 MCP-Atlas distractors. Each retrieval returns the top 50 documents, subject to a budget of 20 retrievals and 100 tool calls per task. Additional evaluations examine performance on the extended same-catalog cohort, portability to a second model family, and effectiveness across heterogeneous MCP services (Sections~\ref{sec:fresh}--\ref{sec:atlas}). Configuration sensitivity and supplementary experimental protocols are reported in Appendix~\ref{app:reproducibility}. Each task is evaluated in one episode, with affected episodes rerun when infrastructure failures occur.

\paragraph{Information available to agents.}
The PlanBench-XL runtime contains 1,665 tools, comprising 185 real tools, 555 blocker variants, and 925 decoys. Its public schema assigns a single declared \texttt{output\_datatype} to each canonical tool. In our PlanBench-XL implementation, ToolDerive uses this field to represent each tool's main output kind.

ToolDerive receives the task description, retrieved tool names, descriptions, schemas, and execution observations. Standard prompts include excerpts from the domain overview; however, the principal comparison and the no-overview control omit this information. Target types, reference answers, gold paths, and routes are withheld from the agents and reserved for evaluation. By default, the environment terminates an episode after three consecutive refused calls. Appendix~\ref{app:prompts} provides the prompts, and Appendix~\ref{app:reproducibility} describes the model-client configuration.

\paragraph{Scoring.} The official PlanBench-XL scoring procedure considers a task successful when the agent produces the correct answer, reaches the target data type, and avoids values returned by blocker tools. It does not require the agent to follow a catalogued gold path. In contrast, BRIA-style success requires both a correct answer and successful invocation of every tool along at least one catalogued gold path. Under the shared interaction limits, an episode that exhausts its retrieval budget without producing an answer is counted as unsuccessful. Details of budget accounting are provided in Appendix~\ref{app:capacc}. We measure reference-route visibility at the episode level. An episode is considered to have visible reference-route coverage if the union of all documents retrieved during that episode contains every tool on at least one catalogued route. This metric does not require the retrieved tools to have been executed or to be simultaneously available along a usable execution branch. For MCP-Atlas, we assign a score of 1 to fulfilled claims, 0.5 to partially fulfilled claims, and 0 to unfulfilled claims. Episodes that do not produce a final answer receive a score of zero. We report mean claim coverage across tasks, using gpt-6-luna as the primary evaluator and a blinded gpt-6-sol judge for a second assessment. The evaluation uses a pass threshold of 0.75.

\paragraph{Fixed-state mechanism studies.}
We conduct retrospective fixed-state analyses to measure the effect of acquisition decisions on one-step retrieval performance. The common-pool policy ladder uses 321 recorded execution states, while the fixed-template target-replay experiment uses 319 matched states (Section~\ref{sec:mechanistic_results}).

In the policy ladder, we vary the instructions and output interfaces provided to the writer. In the target-replay experiment, we change the retrieval target while keeping the interpreted state and query template fixed. Archived retrieval rankings are also used to conduct state-alignment, crossed, and novelty-filtered control analyses.

These experiments isolate the retrieval effects of acquisition-target selection at fixed states. Section~\ref{sec:keytest} examines whether these effects translate into improved task completion when the execution state evolves.

\paragraph{Retrieval outcomes and accounting.}
For task $i$, let $\mathcal P_i$ denote the set of surviving official routes. Given a retrieved document set $D$, we define the minimum number of missing tools as
\[
m_i(D)=\min_{P\in\mathcal P_i}|P\setminus D|.
\]
This quantity represents the smallest number of additional tools needed to make at least one catalogued route fully visible. The one-step route gain is defined as
\[
\Delta_i(D_t,q_t)
=
m_i(D_t)
-
m_i(D_t\cup\mathcal R_k(q_t)).
\]
It measures how much a retrieval query reduces the number of missing tools on the closest available official route. A route is fully visible when $m_i(D)=0$.

We first average route gains within each task and then across tasks, assigning equal weight to every task. Logical request counts include both shared responses and retries. The equal-new-document control matches retrieval novelty according to the number of newly surfaced documents. Resource comparisons use logical request counts, prompt characters, and document counts; we do not report measured token costs or latency. Further details of the retrieval analyses are provided in Appendices~\ref{app:policies}, \ref{app:native} and \ref{app:challenge}.

\paragraph{Statistics.}We report Wilson 95\% confidence intervals for success proportions and paired task-bootstrap 95\% confidence intervals for differences between policies. Exact McNemar tests are used for paired binary outcomes. We distinguish prespecified primary comparisons from retrospective and secondary analyses. Confidence intervals for the latter are nominal and unadjusted.

\section{The Prerequisite Exposure--Selection Gap}\label{sec:mechanistic_results}
This section examines two questions: whether exposing an agent to its unmet execution requirements influences its retrieval-target decisions, and whether selecting targets directly from those requirements improves retrieval. We first compare six acquisition policies at shared execution states. We then conduct a fixed-template intervention to isolate the effect of target selection while keeping query rendering unchanged. In these experiments, ToolDerive's backward-acquisition controller determines both the retrieval target and the corresponding query.
\subsection{From prerequisite exposure to execution-grounded selection}
We evaluate six acquisition policies on the same 321 interpreted execution states. The first policy uses a free-form request that asks the writer to name a capability. The second asks it to infer the missing input from the current execution context. The third exposes the computed frontier but leaves target selection to the writer. The fourth provides the frontier with a nonbinding recommendation, while the fifth explicitly instructs the writer to select a prerequisite from that frontier. The sixth policy is ToolDerive's execution-grounded controller, which uses its native target-selection and query-rendering procedures. The five writer-based policies differ in their prompts and output interfaces.

\textbf{Prerequisite exposure does not govern acquisition.} Across 321 decisions from 63 PlanBench-XL tasks, writers shown the inferred execution frontier select a target outside that frontier in 257 cases (80.1\%). Providing the frontier alone therefore does not reliably guide target selection. Explicitly instructing the writer to choose an unmet prerequisite increases on-frontier selections from 64/321 (19.9\%) to 246/321 (76.6\%). These results reveal a distinction between exposing execution dependencies to an agent and allowing those dependencies to govern its acquisition decisions, motivating acquisition-target selection as an explicit architectural control mechanism.

\begin{figure}[t]\centering
\begin{tikzpicture}[x=0.075cm,y=0.45cm]
\DrawLadder
\end{tikzpicture}
\caption{Task-equal one-step route gain for six acquisition policies, evaluated on 321 states from 63 PlanBench-XL tasks using top-50 retrieval. Exposing the frontier without constraining target selection produces little change relative to the free-form request. Explicit frontier instruction and execution-grounded selection yield higher route gains. Blue indicates ToolDerive; grey indicates writer-based policies.}\label{fig:ladder}
\end{figure}
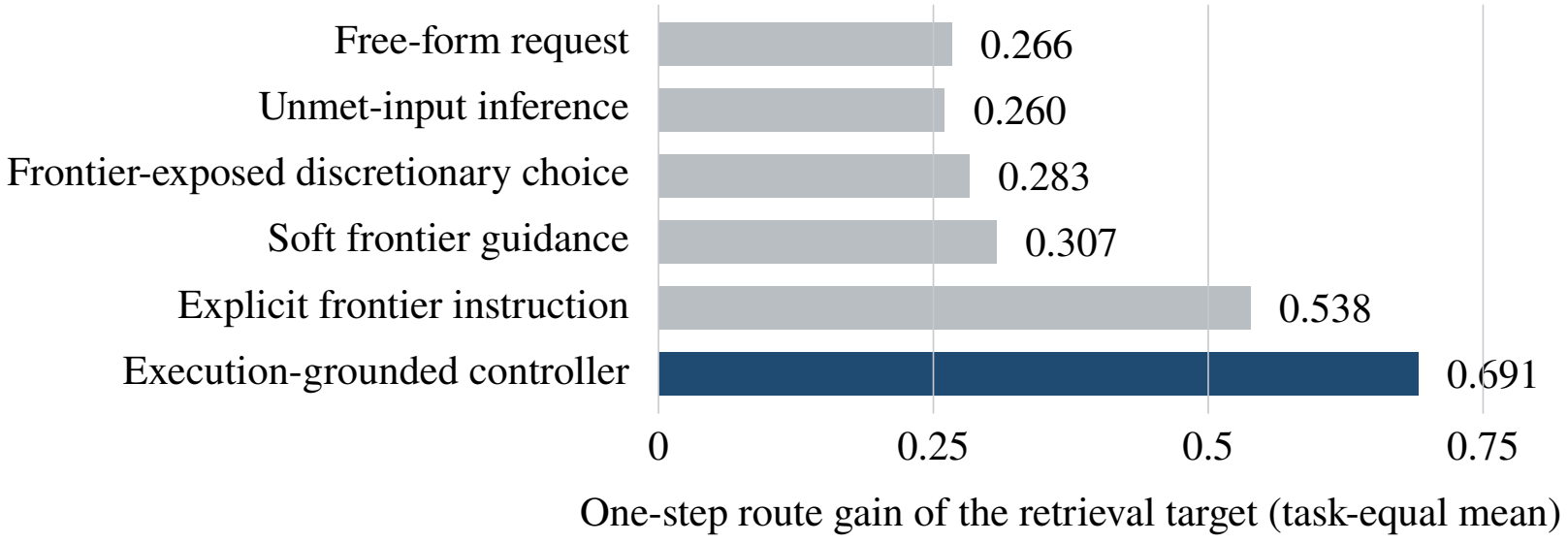

\textbf{Execution alignment improves retrieval utility.} The retrieval results show that exposing the frontier alone provides little improvement over a free-form request. The corresponding task-equal route gains are 0.283 and 0.266, respectively. Soft frontier guidance increases the gain to 0.307, while explicit frontier instruction raises it to 0.538. The highest value, 0.6907, is achieved by ToolDerive's execution-grounded controller. Its gain exceeds that of frontier-exposed discretionary selection by 0.408 (95\% CI [0.307, 0.510]). Unlike the writer-based policies, the controller selects the acquisition target directly from the execution frontier rather than relying on a generative acquisition writer (Figure~\ref{fig:ladder}; Appendix~\ref{app:policies}). 

\textbf{Persistence across model settings.} The same pattern is observed across all evaluated model backbones and reasoning-effort settings. In every setting, writers that receive the inferred frontier without an explicit selection instruction choose an off-frontier target in at least 80\% of decisions. The corresponding ranges across settings are reported in Appendix~\ref{app:policies}.
\subsection{Fixed-template target substitution}
All experimental conditions use the same fixed query template, which requests a \texttt{tool that returns [kind]}. We compare three target-selection conditions. The original-writer-target condition retains the writer's canonicalized proposal generated under explicit frontier instruction. The execution-derived-target condition replaces an off-frontier proposal with the first eligible kind in the inferred frontier. The matched-alternative condition instead substitutes a semantically similar non-frontier target, matched according to held-value availability and the presence of visible reliable producers.

After canonicalization and cached-label alias resolution (Appendix~\ref{app:policies}), the writer's original target belongs to the inferred frontier in 260 of the 319 matched states and is therefore retained. The remaining 59 states require target replacement and provide the cases in which the alternative target choices differ. This design allows the three conditions to be compared across the same 319 matched states. All targets are fixed before reference-route scoring. Appendix~\ref{app:native} describes the matching procedure. 

\textbf{Execution-derived targets improve retrieval under identical rendering.} Across 319 matched states, execution-derived targeting improves task-equal reference-route gain by 0.139 over the matched alternative-target policy and by 0.145 over the original writer-selected policy (Table~\ref{tab:target_replay}). The all-state contrast gives the aggregate benefit; on the 59 replacement states, where target selection changes, the gain is $+0.747$ (Table~\ref{tab:target_replay}).
\begin{table}[htbp]\centering\small
\caption{Fixed-template target-replay results using top-50 retrieval across 319 matched states from 63 tasks. The upper block reports task-equal route gain for each target-selection policy. The lower block reports paired differences, nominal 95\% confidence intervals, and task-level wins, ties, and losses. The first three contrasts use all matched states; the final contrast is restricted to the 59 states requiring target replacement.}\label{tab:target_replay}
\begin{tabular}{@{}lrrl@{}}\toprule
Policy & Route gain & & \\\midrule
Original writer target & 0.5225 & & \\ Matched non-frontier alternative & 0.5288 & & \\ Execution-derived target & 0.6677 & & \\\midrule
Paired contrast & Difference & 95\% interval & Task wins/ties/losses\\\midrule
Execution-derived vs. original & $+0.1452$ & $[0.0947,0.2000]$ & 27/35/1\\ Execution-derived vs. matched & $+0.1389$ & $[0.0905,0.1921]$ & 25/38/0\\ Matched vs. original & $+0.0063$ & $[-0.0180,0.0280]$ & 5/56/2\\ \shortstack[l]{Execution-derived vs. matched\\(replacement states; 59 states/31 tasks)} & $+0.7473$ & $[0.5780,0.9247]$ & --\\\bottomrule\end{tabular}\end{table}
\section{Execution-state alignment in capability acquisition}\label{sec:producer_validation}\label{sec:alignment}
To examine whether retrieval quality depends on matching acquisition targets to the current execution state, we evaluate 65 frozen acquisition targets against 319 recorded execution states using reconstructed stable retrieval rankings (Appendix~\ref{app:challenge}).

\textbf{Execution-state alignment matters.} We compare the observed 
target--state assignments with an exact within-task shuffle that 
preserves the target multiset but breaks the correspondence between 
acquisition targets and their execution states. The observed assignments 
achieve a task-equal route gain of 0.6677, compared with 0.5430 under 
the shuffled expectation. The difference is $+0.1247$ (95\% CI 
$[0.0857, 0.1630]$), with 42 task-level wins, 13 ties, and 8 losses 
(Table~\ref{tab:alignment}). The advantage of the observed assignments over the within-task shuffled expectation demonstrates that retrieval utility depends not only on the acquisition target itself, but also on its alignment with the current execution state. Additional temporal and crossed-residual 
controls are reported in Appendix~\ref{app:challenge}.

\textbf{Gains persist when retrieval is controlled for newly surfaced documents.}
We exclude previously surfaced document IDs and standardize retrieval to 50 newly surfaced documents per query. Under this condition, execution-derived targets achieve a task-equal route-gain advantage of $+0.1421$ over the matched alternative (95\% CI: $[0.0944,0.1960]$). This result indicates that the observed advantage is not explained solely by differences in the number of newly retrieved documents. Additional retrieval-depth and novelty-budget sensitivity analyses are reported in Appendix~\ref{app:native}.

\begin{table}[htbp]\centering\small
\caption{Task-equal route-gain differences for the within-task target-shuffle experiment and the equal-new-document retrieval control. Both comparisons use 319 execution states from 63 tasks and report nominal 95\% confidence intervals. Additional state-alignment controls are reported in Table~\ref{tab:alignment_ext}.}\label{tab:alignment}
\begin{tabular}{@{}lrr@{}}\toprule Comparison (states/tasks) & Difference & 95\% interval\\\midrule
\shortstack[l]{Execution-derived target vs. within-task\\shuffled expectation (319/63)} & 0.1247 & $[0.0857,0.1630]$\\
\shortstack[l]{Execution-derived vs. matched alternative,\\equal 50 novel documents (319/63)} & 0.1421 & $[0.0944,0.1960]$\\\bottomrule\end{tabular}\end{table}

\section{Agent performance}\label{sec:end_to_end}\label{sec:results}

\subsection{Isolating who chooses the target}\label{sec:keytest}

Sections~\ref{sec:mechanistic_results} and~\ref{sec:alignment} examine the effects of retrieval-target selection at fixed execution states. Here, we investigate whether assigning target selection to the execution-grounded controller rather than a discretionary writer improves end-to-end task completion.

We conduct a prespecified intervention to isolate the effect of acquisition-target selection while holding prerequisite exposure constant. The experiment uses a fixed subset of 60 tasks from the additional evaluation cohort. Details of cohort construction and prespecification are provided in Appendix~\ref{app:reproducibility}.

Both conditions use gpt-6-luna at maximum reasoning effort and run a single execution loop with the same retriever, tool pool, interaction limits, and recovery procedures. Planner continuation is disabled in both conditions. Each proposed target is converted into a retrieval query using a frozen template: ToolDerive's template is used for kinds with an open leaf, while other targets use \texttt{tool that returns [kind]}. Requests for targets outside the inferred frontier are charged against the kind named by the writer.

In the first condition, the execution-grounded controller computes the acquisition target directly from the execution dependencies. In the comparison condition, a frontier-exposed discretionary writer receives the same unmet-input list but chooses which capability to retrieve next. Thus, both conditions have access to the same prerequisite information, and the primary difference is the policy responsible for selecting the acquisition target. The primary contrast and its success criterion were specified and recorded before execution (Appendix~\ref{app:reproducibility}).

As a supplementary comparison, we evaluate a writer that receives no unmet-input list on 24 common tasks. Execution-grounded selection also achieves higher task success in this setting, solving 16 of 24 tasks compared with 4 of 24 for the writer (Appendix~\ref{app:reproducibility}).

\begin{table}[!ht]\centering\small
\caption{Prespecified target-selection intervention on 60 tasks under the official scorer; execution loop, retrieval environment, rendering rules and accounting are shared across arms. The execution-grounded-controller vs. frontier-exposed-writer contrast is the prespecified primary contrast.}\label{tab:keytest}
\begin{tabular}{@{}lrrr@{}}\toprule Target-selection policy & Tasks solved & Success & Complete route exposed\\\midrule
Frontier-exposed discretionary writer & 5/60 & 8.3\% & 11/60\\
Execution-grounded controller & \textbf{34/60} & \textbf{56.7\%} & 43/60\\\midrule
Paired improvement (controller vs. frontier-exposed writer) & \multicolumn{3}{r}{$+48.3$ percentage points; 95\% paired CI $[33.3,63.3]$}\\\bottomrule\end{tabular}\end{table}

Execution-grounded selection completes 34 of 60 tasks, compared with 5 of 60 for the prerequisite-informed writer (Table~\ref{tab:keytest}), yielding an improvement of 48.3 percentage points (95\% CI [33.3, 63.3]; 32 controller-only and three writer-only successes; exact McNemar $p=4.2\times10^{-7}$). The prespecified contrast demonstrates that transferring acquisition-target selection from a prerequisite-informed discretionary writer to the execution-dependency model substantially improves task completion under shared execution, rendering and accounting rules.

The exposure--selection gap also manifests during live execution. Despite receiving the inferred unmet-input frontier, the discretionary writer names an open leaf in only 55 of 667 acquisition requests (8.2\%). Furthermore, it uses an average of 74.4 recorded model calls per task, compared with 44.1 for the execution-grounded controller. Thus, the controller achieves substantially higher task completion with fewer model calls within this controlled intervention (Appendix~\ref{app:reproducibility}).

\subsection{End-to-end performance on PlanBench-XL}\label{sec:system_benchmarks}\label{sec:official}
Under the shared-harness protocol of Section~\ref{sec:experiments}, ToolDerive without planner continuation achieves \MTxOffPct\% official task success on the shared PlanBench-XL evaluation cohort, compared with \MBxOffPct\% for BRIA's released implementation (\MTxOff{} versus \MBxOff{} of 75 tasks): an absolute improvement of \PrTxBxOd{} percentage points (Table~\ref{tab:system}).

\begin{table}[t]\centering\small
\caption{Principal shared-harness comparison of BRIA's released code and ToolDerive (without planner continuation) on the shared PlanBench-XL evaluation cohort, gpt-6-luna at maximum effort. Both configurations are run afresh without the domain overview. Official: the benchmark's scorer (correct answer, target data type reached, no blocker-returned value). BRIA-style: correct answer and all tools of one gold path, computed from each episode's selected tool calls. Requests: logical model requests including retries, per attempted task and per official success. Pairs: tasks solved only by ToolDerive / only by BRIA's code (official scorer), with the exact McNemar $p$-value.}\label{tab:system}
\begin{tabular}{@{}lrrrrl@{}}\toprule Method & Official & BRIA-style & Requests/task & Requests/solved & Pairs\\\midrule
BRIA, released code & \MBxOff/75 & \MBxBs/75 & \MBxMc & \MBxRps & \\
ToolDerive & \textbf{\MTxOff/75} & \textbf{\MTxBs/75} & \MTxMc & \MTxRps & \PrTxBxOg/\PrTxBxOl, $p=\PrTxBxOp$\\
\bottomrule\end{tabular}\end{table}
\textbf{End-to-end gains.} Under the official scorer, the Wilson 95\% intervals are [\MTxOffLo,\MTxOffHi] for ToolDerive and [\MBxOffLo,\MBxOffHi] for BRIA, and the paired gain is \PrTxBxOd{} percentage points [\PrTxBxOlo,\PrTxBxOhi] (exact McNemar $p=\PrTxBxOp$), with \PrTxBxOg{} ToolDerive-only and \PrTxBxOl{} BRIA-only successes. The improvement also holds under BRIA-style scoring (\MTxBs/75 versus \MBxBs/75; paired gain \PrTxBxBd{} points [\PrTxBxBlo,\PrTxBxBhi], $p=\PrTxBxBp$).

\textbf{Resource profile.}
ToolDerive computes acquisition targets and producer queries without separate generative acquisition requests. Although semantic interpretation and reconciliation increase logical model requests per attempted task (38.2 versus 24.7 for BRIA), its higher completion rate reduces the aggregate request count per successful task to 54.0, compared with 142.4 for BRIA. Detailed resource accounting is reported in Appendix~\ref{app:reproducibility}.

\paragraph{Acquisition-driven completion gains.} ToolDerive exposes a complete reference route in 62 of 75 episodes, compared with 17 for BRIA. Of ToolDerive's \PrTxBxOg{} exclusive successes, 41 occur in episodes where only ToolDerive exposes a complete reference route, which links the completion advantage to capability acquisition. The paired route-visibility decomposition (Table~\ref{tab:route_exposure_outcome}) and the residual acquisition and execution failures are analyzed in Appendix~\ref{app:reproducibility}.

An additional evaluation with MCP-Zero is reported in Appendix~\ref{app:mcpzero}. Descriptive configuration-sensitivity analyses are reported in Appendix~\ref{app:cohort}.

\subsection{Additional-task validation}\label{sec:fresh}
Beyond BRIA's 75 tasks, ToolDerive is evaluated on \PoolExtraN{} further tasks of the same catalog (the tasks of the additional cohort outside BRIA's cohort). Counting each of the \PoolN{} distinct tasks once, with its shared-harness episode if it belongs to BRIA's cohort and its additional-cohort episode (standard prompts and planner continuation) otherwise, ToolDerive solves \PoolOff{} (\PoolOffPct\%; Wilson 95\% CI [\PoolOffLo,\PoolOffHi]) under the official scorer and exposes a complete reference route in \PoolVis{} (\PoolVisPct\%), using gpt-6-luna at maximum reasoning effort. The acquisition architecture also operates without structural modification on Gemini~3.1 Flash-Lite, demonstrating its applicability across two model families. Backbone-specific retrieval and completion results on the additional cohort are reported in Appendix~\ref{app:fresh}.

\subsection{Route acquisition dynamics}\label{sec:provenance}
\begin{figure}[t]\centering
\begin{tikzpicture}[x=0.5cm,y=0.042cm,font=\footnotesize]
\foreach \y in {0,25,50,75,100}{\draw[mutedgray!45,line width=.3pt] (0,\y)--(20.5,\y); \node[left,xshift=-1pt] at (0,\y){\y};}
\foreach \x in {1,5,10,15,20}{\draw[mutedgray!45,line width=.3pt] (\x,0)--(\x,100); \node[below,yshift=-1pt] at (\x,0){\x};}
\DrawCurveG
\node[rotate=90,anchor=south] at (-2.1,50){Tasks with a complete route visible (\%)};
\node[anchor=north] at (10.5,-11){Retrievals used};
\draw[controlblue,line width=1.1pt] (9.5,25)--(11,25) node[right,black]{additional evaluation cohort (\GN{} tasks), maximum effort};
\end{tikzpicture}
\caption{Complete reference-route visibility by retrieval count on the additional evaluation cohort (\GN{} tasks). Retrieval 1 uses task-text relevance; later retrievals include forward, backward and planner-phase discovery. Route visibility is reconstructed from up to six catalogued routes per episode; benchmark-wide visibility totals are reported in Appendix~\ref{app:curves}.}\label{fig:curve}
\end{figure}
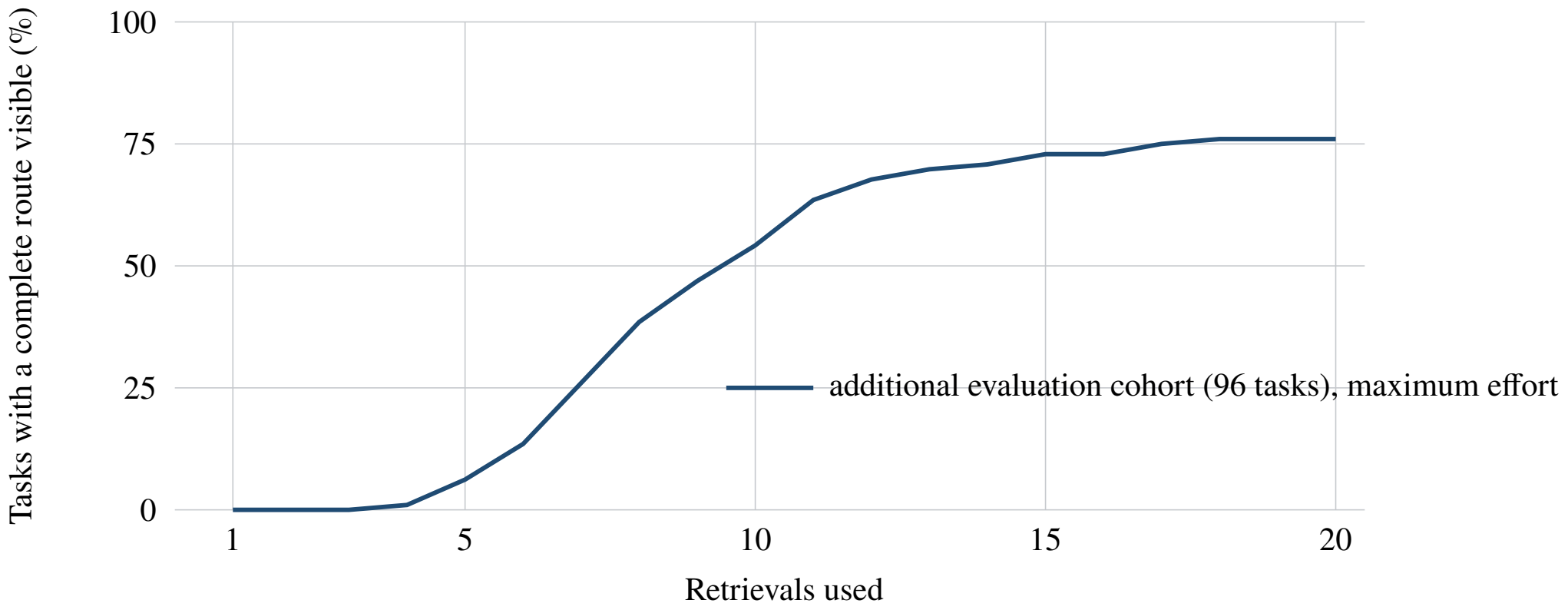

Figure~\ref{fig:curve} illustrates the progression from initial relevance retrieval, which exposes no complete reference route, to complete reference-route discovery. Among the \PvGrecon{} complete-route discoveries reconstructed from execution traces, \PvGcompBwd{} (95.9\%) occur during backward acquisition, identifying it as the dominant observed discovery mechanism. The median retrieval count is \PvGmed{}.

\subsection{Complementary evaluation on MCP-Atlas}\label{sec:atlas}
We evaluate ToolDerive on a validated, read-only MCP-Atlas subset comprising 49 tasks across 20 MCP servers, comparing it with the official MCP-Zero and released BRIA implementations (Table~\ref{tab:atlas_threeway}; Appendix~\ref{app:atlas}). ToolDerive attains the highest primary-judge claim coverage and the most tasks passing the 0.75 threshold.

\begin{table}[t]\centering\small
\caption{Three-way MCP-Atlas comparison on the validated evaluation subset (49 tasks). Claim coverage uses gpt-6-luna as the primary judge; a task passes at coverage $\geq0.75$. Second-judge (gpt-6-sol) coverage uses the 47 tasks with answers from both ToolDerive and BRIA; MCP-Zero is restricted to those tasks.}\label{tab:atlas_threeway}
\begin{tabular}{@{}lrrr@{}}\toprule
Method & Claim coverage (49) & Tasks passed & Second judge (47)\\\midrule
ToolDerive & 0.797 & 34/49 & 0.798\\
MCP-Zero (official code) & 0.547 & 20/49 & 0.542\\
BRIA (released code) & 0.401 & 15/49 & 0.421\\
\bottomrule\end{tabular}\end{table}

\textbf{Paired primary-judge comparisons.} ToolDerive's mean-coverage gain is +0.251 over MCP-Zero (95\% CI [0.135,0.373]) and +0.397 over BRIA ([0.270,0.524]). Exclusive passes at the 0.75 threshold are 17 versus 3 for MCP-Zero ($p=0.0026$) and 21 versus 2 for BRIA ($p=6.6\times10^{-5}$).

\textbf{Blinded second-judge check.} A blinded second judge preserves the method ordering on the paired 47-task subset (Table~\ref{tab:atlas_threeway}). Detailed judge-agreement statistics appear in Appendix~\ref{app:atlas}.

\section{Related work}\label{sec:related_work}

Existing approaches to tool acquisition differ in how they determine which capability an agent should retrieve. We review work on model-directed requests, dependency-aware retrieval, and backward planning and service composition. ToolDerive relates to all three areas, but focuses specifically on whether unresolved execution dependencies should determine the next retrieval target. Our experiments examine this decision separately from the process of formulating the retrieval query.

\paragraph{Model-directed active discovery.}
Several approaches allow LLM agents to interleave reasoning and action, retrieve tools from large collections, or combine tool discovery with execution. Examples include ReAct, ToolLLM, RAG-MCP, AnyTool, and DeepAgent~\citep{react2023,toolllm2024,ragmcp2025,anytool2024,deepagent2026}. Other systems investigate model-generated capability requests, intention graphs, and proactive retrieval, including MCP-Zero, SING, and ToolOmni~\citep{mcpzero2025,mcpzerocode2025,sing2026,toolomni2026}. Related approaches explore interaction feedback, multi-turn search, query planning, dependency-conditioned retrieval, plan-first signatures, and synthetic queries or intent extraction~\citep{xu2024iterative,toolreagt2025,toolsearcher2026,toolqp2026,dtdr2026,planretrieve2026,reinvoke2024}.

BRIA, our principal comparator, uses a structured request in which the model specifies a missing capability and the controller converts that request into a retrieval query~\citep{bria2026}. Both BRIA and ToolDerive incorporate execution feedback, but they differ in how the retrieval target is determined. BRIA delegates acquisition-objective selection to the language model, whereas ToolDerive derives the target from unresolved execution dependencies. The experiments in Sections~\ref{sec:mechanistic_results}--\ref{sec:producer_validation} and~\ref{sec:keytest} examine the consequences of this distinction, including interventions that hold query rendering constant.

\paragraph{Dependency-aware retrieval.}
Several approaches use relationships between tools, producer dependencies, and feasibility constraints to improve retrieval and planning~\citep{toolnet2024,controlllm2024,graphragtool2025,tgr2025,gtool2026,skilldag2026,graphofskills2026,segos2026,tooltree2026,digplan2026,hyset2026,naviagent2026,innout2026,statepath2026,hyperagent2026,libra2026,cgap2026,actionrag2026,zhu2026depcomplete,topt2026,graphtoolcall,shen2026toolgraph}.

Two particularly relevant approaches are NaviAgent and In-N-Out. NaviAgent learns a global API/parameter navigation graph, updates it using interaction feedback, and directs an LLM to retrieve APIs that provide unavailable inputs~\citep{naviagent2026}. In-N-Out studies parameter-level producer relationships and prerequisite API retrieval using annotated or inferred API dependency graphs~\citep{innout2026}.

ToolDerive builds on dependency-aware retrieval and backward reasoning, but its contribution is not simply to represent tool relationships or retrieve prerequisite producers. It formalizes acquisition-target selection as a distinct control decision, derives the next capability to acquire from evolving execution dependencies before its implementing producer is known, and separates this decision from query rendering. The resulting framework provides both an architectural mechanism for active capability acquisition and a controlled setting for evaluating how acquisition-target selection affects retrieval and end-to-end execution.
Our central research question is complementary to dependency-aware retrieval: whether exposing execution prerequisites to an agent is sufficient to govern its acquisition decisions. Rather than evaluating dependency information solely through downstream retrieval or task success, we measure the relationship between prerequisite exposure and target selection directly. The resulting Prerequisite Exposure--Selection Gap motivates EGCA, while ToolDerive provides a concrete mechanism for investigating and addressing this gap through controlled retrieval and execution experiments.
\paragraph{Backward planning and service composition.}
Backward reasoning has also been studied in semantic service composition, where services are described through their inputs and outputs and composition proceeds from desired outputs toward the inputs needed to produce them~\citep{bleul2006,juszczyk2007,sdc2016}. ENQUIRER combines hierarchical planning with information gathering when the world state is incomplete~\citep{kuter2005}. Vaculín et al.\ use planning and semantic discovery to resolve mediation requirements, including settings with asymmetric process visibility~\citep{vaculin2009}. Reverse Chain applies backward reasoning to LLM-based multi-API planning, while leaving API selection and argument completion to the model~\citep{reversechain2024}.

ToolDerive uses backward derivation for active discovery in partially observed natural-language tool catalogs. It identifies unresolved input requirements from the current execution state and retrieves their producers before the identities of those tools are known.

\paragraph{Behavioral gaps and retrieval evaluation.}
Previous studies have examined situations in which agents recognize a need for a tool or action but fail to act on that information. The knowing--doing gap addresses this problem in tool use~\citep{cheng2026knowing}, while studies using oracle next-tool suggestions reveal additional failures during multi-turn interactions~\citep{hwang2026toolgraph}. Other work shows that agents can retrieve useful information from their environment without successfully incorporating it into subsequent decisions~\citep{englander2026ignore}.

Related research examines search drift by tracking unresolved subquestions under a fixed retrieval backend~\citep{executionrag2026}, as well as retrieval completeness and the resource costs associated with missing prerequisites~\citep{zhang2026completeness}. ToolTree, DiG-Plan, and HYSET investigate trajectory- or set-level retrieval, while ToolLIFT maps trajectories to workflow graphs~\citep{tooltree2026,digplan2026,hyset2026,toollift2026}.

Our Prerequisite Exposure--Selection Gap addresses a more specific question: when an execution requirement is inferred but its producer has not yet been retrieved, does that requirement determine the agent's next retrieval target? We measure target adherence separately from retrieval success and examine their relationship through fixed-template target substitution, execution-state alignment controls, and an end-to-end intervention that changes the acquisition-target selection policy.

\section{Discussion}\label{sec:limitations_conclusion}
\textbf{Acquisition control as an architectural decision.}
Our findings reveal that exposing execution requirements and governing acquisition through those requirements are distinct architectural choices. EGCA treats acquisition-target selection as an explicit control decision, separating it from semantic interpretation and query rendering. ToolDerive realizes this principle through an evolving task-local dependency model that identifies unresolved execution requirements before their implementing producers are known. While the controlled experiments focus on typed dependency-intensive tasks, the separation of acquisition-target selection from query rendering provides a broader framework for designing and evaluating active tool discovery in LLM agents.

\textbf{Complementary evaluation settings.} PlanBench-XL provides controlled evidence for execution-grounded acquisition in dependency-intensive tasks, while MCP-Atlas provides a complementary evaluation of the broader ToolDerive architecture on a validated, read-only subset of 49 tasks across 20 MCP servers; this evaluation does not isolate the contribution of execution-grounded target selection.

\textbf{Limitations.} The controlled acquisition evidence comes from one retail benchmark whose typed tasks are identifier lookups through linked records and whose tools expose a single main output datatype, the abstraction ToolDerive follows. Our semantic-label consistency check is within-sample and uses the benchmark's canonical datatypes. Therefore generalization to interfaces without declared types remains untested. Frontier adherence is measured by normalized-label matching against the controller-computed frontier rather than semantic equivalence. Consequently, semantically equivalent paraphrases may be classified as off-frontier, potentially overestimating semantic non-adherence. Moreover, an off-frontier target is not necessarily incorrect. The eligible frontier contains a single unmet kind in 316 of 321 states, so the experiments provide limited evidence about prioritization when multiple prerequisites are simultaneously eligible. The prespecified end-to-end intervention compares execution-grounded selection with a frontier-exposed discretionary writer; the explicit-frontier-instruction policy is evaluated in the fixed-state policy ladder and retrieval studies, rather than as a separate end-to-end arm. 

The overall operation of ToolDerive incurs additional model-inference overhead for interpreting retrieved tool descriptions, reconciling semantic labels, and supporting planning and recovery. Thus, execution-grounded acquisition does not necessarily minimize model usage per attempted task. Reducing this overhead while preserving the benefits of controller-governed acquisition remains an important direction for future work. This study does not provide a direct experimental comparison with existing dependency-aware retrieval approaches; that comparison is left for future work. 

\textbf{Conclusion.} Active tool discovery requires agents to acquire capabilities that task descriptions may never express but execution demands. We identify and measure the Prerequisite Exposure--Selection Gap, formulate Execution-Grounded Capability Acquisition and introduce ToolDerive, which realizes the principle through backward reasoning over a task-local dependency model, acquiring unseen producers as execution requirements emerge. Controlled retrieval interventions establish the utility of execution-derived targeting, and a prespecified end-to-end intervention shows that transferring acquisition-target selection from a prerequisite-informed discretionary writer to the execution-dependency model substantially improves task completion. Evaluations on PlanBench-XL and a validated MCP-Atlas subset further demonstrate the practical effectiveness of the resulting architecture.

These findings establish acquisition-target selection as a consequential architectural decision in active tool discovery: agents must retrieve not merely what is relevant to a task, but what its execution requires.

\appendix
\section{Implementation, supplementary evaluations and statistical definitions}\label{app:reproducibility}
In our experiments, retrieval uses cosine similarity over cached \texttt{Qwen/Qwen3-Embedding-0.6B} document vectors. Route visibility is evaluator-only which means a task is visible when retrieval returns every tool on a catalogued route (Appendix~\ref{app:curves}). Bootstrap intervals use 10,000 complete-task resamples, or 20,000 for the supplementary target-selection intervention.

\subsection{Model, shared-harness protocol and resource accounting}
Model configuration (November 2026). In the shared-harness comparison, BRIA's upstream controller, prompts, executor and scorer are unchanged (commit \texttt{5a33c8c} from the authors' official implementation). Both agents use the frozen Qwen3-Embedding-0.6B index, BRIA's top-50 adaptive retrieval over 1,761 documents, and caps of 20 retrievals and 100 tool calls, with gpt-6-luna as the backbone. Malformed structured responses are retried under a fixed formatting policy, with retries included in logical request accounting. Transport failures are reported separately. Non-object replies are retried up to three times and once more with a format instruction; retries (\MBxRetries{} in BRIA's maximum-effort run) count toward requests, but BRIA's controller does not see failed replies.

\paragraph{Cohort and prompt context.} The principal paired comparison and target-selection interventions use newly evaluated episode outcomes; the continuation cohort combines \CXreusedN{} archived and \CXnewN{} newly generated episodes. Standard prompts include the first 3,200 characters of the domain overview for goal grounding and 1,500 for planner context. Both excerpts are omitted in the no-overview control and principal shared-harness comparison.

\paragraph{Resource accounting.} Across the 75 tasks, ToolDerive issues 2,863 logical model requests versus 1,851 for BRIA. Of its \MTxMc{} requests per task, 32.6 (85\%) support interpretation of retrieved documents and kind reconciliation; the remaining 5.6 cover planning, grounding, value checking, answer composition and repair. Acquisition targets, queries and typed tool calls are selected in code rather than through separate generative acquisition requests.

\paragraph{Retrieval-cap accounting.}\label{app:capacc}
Under the shared 20-retrieval cap, \MBxUnsc{} of 75 BRIA episodes terminate before producing a final answer. These episodes receive no evaluator score and are counted as unsuccessful under both success metrics.

\subsection{Supplementary diagnostics and intervention details}
\emph{Relationship between scoring criteria.} The official scorer requires reaching the target type without returning a blocker value, whereas BRIA-style scoring requires a catalogued gold path and ignores blockers. The criteria agree on 316 of 321 evaluated episodes; the five disagreements (four official-only and one BRIA-style-only) reflect these differences.

\begin{table}[htbp]\centering\small
\caption{Agreement between the official and BRIA-style success criteria for ToolDerive configurations (one episode per task and evaluation). Official only / BRIA-style only count episodes that satisfy exactly one criterion; the last row pools the four evaluations.}\label{tab:scorer_agreement}
\begin{tabular}{@{}lrrrr@{}}\toprule Configuration & Episodes & Official & BRIA-style & Official only / BRIA-style only\\\midrule
Medium effort (first run) & 75 & \CMoff & \CMsucc & \CMoffOnly/\CMbriaOnly\\
Medium effort (second run) & 75 & \RMoff & \RMsucc & \RMoffOnly/\RMbriaOnly\\
Maximum effort with continuation & 75 & \CXoff & \CXsucc & \CXoffOnly/\CXbriaOnly\\
Additional evaluation cohort & \GN & \GOsucc & \GBsucc & \GoffOnly/\GbriaOnly\\\midrule
All four evaluations & \PoolBranchEps & \PoolAgOff & \PoolAgBs & \PoolAgOffOnly/\PoolAgBsOnly\\\bottomrule\end{tabular}\end{table}

\paragraph{Reachability check.} We test reachability by closing the task's initial data types under the input/output relations of retrieved genuine tools. Because retrievals are pooled across an agent's investigation branches, this is an optimistic estimate: an episode is reachable if the pooled tools admit a derivation, even if no single branch exposed them together. All 66 successful episodes (13 BRIA and 53 ToolDerive) are reachable. Among BRIA's 62 unsuccessful episodes, 55 are unreachable; of ToolDerive's 22 unsuccessful episodes, 11 lack a derivation and 11 have an available derivation that execution does not complete (Table~\ref{tab:failure_counts}). Conditional on reachability, success is 13/20 for BRIA and 53/64 for ToolDerive.

\paragraph{Failure decomposition.} Table~\ref{tab:failure_counts} further breaks down the 11 execution-incomplete episodes and reports retrieval-budget exhaustion and kind-split counts.

\begin{table}[htbp]\centering\small
\caption{Categorical counts for ToolDerive's 22 unsuccessful episodes in the shared-harness comparison (75 tasks).}\label{tab:failure_counts}
\begin{tabular}{@{}lr@{}}\toprule Category & Episodes\\\midrule
No derivation from retrieved genuine tools (acquisition) & 11\\
Derivation available, execution incomplete & 11\\
\quad blocker-value acceptance & 4\\
\quad unresolved label equivalence & 3\\
\quad typed-budget termination & 3\\
\quad interface-reliability classification & 1\\\midrule
Episodes exhausting the retrieval budget (of 75) & 16\\
Episodes exhausting the tool-call budget (of 75) & 0\\
Kind splits (the repair for mislabelled values), unsolved (of 22) / solved (of 53) & 3 / 7\\\bottomrule\end{tabular}\end{table}

\paragraph{Semantic-label consistency.} A retrospective comparison with evaluator-only canonical datatypes yields 99.0\% output-label and 95.2\% input-label agreement. Because the label-to-datatype mappings were fitted on the same cards used for this diagnostic, these are within-sample agreement figures rather than independent estimates of label accuracy; residual ambiguities are handled through execution-conditioned reconciliation and kind repair.

\paragraph{Paired route visibility and outcomes.} Table~\ref{tab:route_exposure_outcome} decomposes the 75 shared-harness tasks by which system exposes a complete reference route. ToolDerive exposes one in 62 of 75 episodes, compared with 17 for BRIA. The paired decomposition associates ToolDerive's completion advantage primarily with differential capability acquisition. 41 of its \PrTxBxOg{} exclusive successes occur when only ToolDerive exposes a complete reference route.

\begin{table}[htbp]\centering\small
\caption{Paired route-visibility and official-success decomposition on the shared PlanBench-XL evaluation cohort. Visibility is the episode-level retrieval metric defined in Section~\ref{sec:experiments}. The final column gives ToolDerive-only / BRIA-only official successes.}\label{tab:route_exposure_outcome}
\begin{tabular}{@{}lrrrr@{}}\toprule
Visibility pattern (ToolDerive / BRIA) & Tasks & ToolDerive solved & BRIA solved & TD-only / BRIA-only\\\midrule
ToolDerive only & 47 & 42 & 1 & 41 / 0\\
Both & 15 & 10 & 10 & 3 / 3\\
BRIA only & 2 & 0 & 1 & 0 / 1\\
Neither & 11 & 1 & 1 & 1 / 1\\\midrule
Total & 75 & \MTxOff{} & \MBxOff{} & \PrTxBxOg{} / \PrTxBxOl{}\\\bottomrule
\end{tabular}
\end{table}

\paragraph{Supplementary target-selection sensitivity.} A 32-task rerun examined sensitivity to alternative retry-accounting policies. The execution-grounded controller solved 19/32 tasks, compared with 4/32 for the controller-frontier-accounting writer and 5/32 for the writer-target-accounting writer; the prespecified execution-grounded versus writer-target-accounting contrast was $+43.75$ percentage points. The rerun shares 24 tasks with the 60-task intervention below, so it is a sensitivity analysis rather than an independent replication.

\paragraph{Prespecified target-selection intervention (execution-grounded controller, frontier-exposed writer, and no-frontier writer).} The primary contrast and success criterion were specified and recorded before execution. The 60 tasks are tasks 1--24 and 33--68 of the same fixed ordering. The secondary no-frontier writer condition is evaluated on the fixed 24-task subset (tasks 1--24) to bound computational cost. On this common subset, the execution-grounded controller, frontier-exposed writer, and no-frontier writer solve 16, 3 and 4 tasks, respectively. The prespecified pass rule required the difference between the execution-grounded controller and frontier-exposed writer to be at least $+0.25$ with a paired-bootstrap lower bound above zero; the observed difference is $+0.483$ with lower bound $0.333$. The secondary execution-grounded-controller vs. no-frontier-writer contrast, on the 24 tasks run with the no-frontier writer, is $+50.0$ percentage points (95\% CI [25.0,70.8]; 13 controller-only, one no-frontier-writer-only; exact McNemar $p=1.8\times10^{-3}$). Operationally, 55 of the frontier-exposed writer's 667 requests (8\%) named an open leaf, and the frontier-exposed writer uses 74.4 recorded model calls per task against 44.1 for the execution-grounded controller; on the 24 tasks run with the no-frontier writer, 16 of its 282 requests (6\%) named an open leaf and it uses 78.7 recorded model calls per task.

\subsection{Descriptive configuration sensitivity on PlanBench-XL}\label{app:cohort}
Table~\ref{tab:cohort} reports descriptive sensitivity across reasoning effort, domain context and planner continuation; these configurations are not controlled component ablations.

\begin{table}[htbp]\centering\small
\caption{Descriptive configuration sensitivity on PlanBench-XL (gpt-6-luna). BRIA-style success requires a correct answer and every tool on one gold path. Brackets show Wilson 95\% CIs. All runs use the shared Qwen3-Embedding-0.6B top-50 retriever over 1,761 documents. The maximum-effort continuation cohort includes \CXreusedN{} reused episodes.}\label{tab:cohort}
\begin{tabular}{@{}lrr@{}}\toprule Configuration & Success (\%) & Tasks solved\\\midrule
BRIA released code, maximum effort & \MBxBsPct{} [\MBxBsLo,\MBxBsHi] & \MBxBs/75\\
\midrule
ToolDerive, medium effort (first run) & \textbf{\CMpct} [\CMlo,\CMhi] & \textbf{\CMsucc/75}\\
ToolDerive, medium effort (second run) & \textbf{\RMpct} [\RMlo,\RMhi] & \textbf{\RMsucc/75}\\ ToolDerive, medium effort, no domain overview & \NoOvpct{} [\NoOvlo,\NoOvhi] & \NoOvsucc/75\\ ToolDerive, maximum effort, with overview/continuation & \textbf{\CXpct} [\CXlo,\CXhi] & \textbf{\CXsucc/75}\\ ToolDerive, max. effort, no overview/continuation & \textbf{\MTxBsPct} [\MTxBsLo,\MTxBsHi] & \textbf{\MTxBs/75}\\ \bottomrule\end{tabular}\end{table}

\subsection{Route-acquisition dynamics across configurations}\label{app:curves}
Figure~\ref{fig:curve} reports reconstructed route-acquisition totals. Initial task-text retrieval exposes no complete reference route in any evaluated configuration. In the additional cohort, the first backward retrieval returns \PvGbwdShare\% of shortest-visible-route tools, compared with \PvGtaskShare\% from task text and \PvGfwdShare\% from initial forward discovery. Across 225 episodes in the three shared runs, no traceable episode has a complete route before its first backward retrieval (\PoolSharedBefore{} of \PoolSharedRecon{}); backward retrieval completes the route in \PoolSharedBwd{} episodes and planner-phase retrieval in \PoolSharedPlan{}, with a median of \PvCMmed{} retrievals per run. Reconstruction considers at most six catalogued routes per episode, so its visibility counts are conservative relative to the benchmark flag. Reconstructed/official totals are \PvGtwenty/\GVsucc{} of \GN{} tasks for the additional cohort and \PoolSharedTwenty/\PoolSharedVis{} of the 225 shared-run episodes.

\subsection{State-preserving planner recovery}\label{app:continuation}
Planner continuation is an optional, state-preserving recovery mode: it retains dependency and execution state so newly available typed steps can resume without another retrieval. Eligible planner searches use state-derived queries (Appendix~\ref{app:queries}), while general exploration retains its native, model-directed acquisition policy. The typed phase of Algorithm~\ref{alg:toolderive} is unchanged. Planner continuation is disabled in the principal shared-harness comparison and in both prespecified target-selection interventions.

\subsection{Additional MCP-Zero baseline on PlanBench-XL}\label{app:mcpzero}
The authors' official MCP-Zero implementation~\citep{mcpzero2025,mcpzerocode2025}, with benchmark-specific integration, is evaluated on the same PlanBench-XL evaluation cohort using gpt-6-luna at maximum effort, the frozen Qwen3-Embedding-0.6B top-50 retriever and shared pool, the same scorers, no domain overview, and caps of 20 retrievals, 100 tool calls and 200 model decisions. Under the shared PlanBench-XL retrieval environment and interaction caps, it achieves 13.3\% official success (10/75), 12.0\% BRIA-style success (9/75) and complete-reference-route visibility in 12/75 episodes; its mean retrieval, tool-call and model-request counts are 18.75, 3.93 and 26.09, respectively. This descriptive evaluation is separate from the principal paired comparison.

\subsection{Additional evaluation cohort and second backbone}\label{app:fresh}
Table~\ref{tab:fresh} reports ToolDerive on the additional evaluation cohort with each backbone.
\begin{table}[htbp]\centering\small
\caption{ToolDerive on the additional evaluation cohort (one run per task and backbone). Rows differ in backbone and reasoning effort. Requests are logical model requests per task; gpt-6-luna averages \GRt{} retrievals per task.}\label{tab:fresh}
\begin{tabular}{@{}lrrrrr@{}}\toprule Backbone & BRIA-style & Official & Route visible & Requests/task & Tool calls/task\\\midrule
gpt-6-luna, maximum effort & \GBsucc/\GN & \GOsucc/\GN & \GVsucc/\GN & \GMc & \GTc\\ Gemini 3.1 Flash-Lite, medium effort & \GmBria/\GN & \GmOff/\GN & \GmVis/\GN & \GmMc & \GmTc\\\bottomrule\end{tabular}\end{table}

\section{MCP-Atlas validation set and judging}\label{app:atlas}
We evaluate the methods in a local sandbox of 20 MCP servers that require no API keys. A task is retained only if replaying its reference tool calls completes without error, the resulting live outputs provide evidence for every reference claim, and all tools in its reference trajectory belong to the agent's 96-tool read-only pool. The pool excludes mutating tools and three code-execution tools appearing in some reference trajectories. These criteria yield \AtN{} evaluation tasks (Section~\ref{sec:atlas}).

Fulfilled, partially fulfilled and unfulfilled claims receive scores of 1, 0.5 and 0, respectively. We report mean task-level claim coverage across tasks, assigning zero coverage to episodes without a final answer. A task passes at coverage $\geq0.75$. The primary judge is gpt-6-luna; gpt-6-sol serves as the blinded second judge.

Across all 49 tasks, the primary judge assigns mean coverage of 0.797, 0.547 and 0.401 to ToolDerive, MCP-Zero and BRIA, respectively. BRIA's mean over its 47 answered episodes is 0.418. On the common 47-task subset answered by both ToolDerive and BRIA, the second judge preserves the method ordering, assigning coverage of 0.798, 0.542 and 0.421, respectively, with MCP-Zero evaluated on the same subset. Across all 49 tasks, the second judge's MCP-Zero mean is 0.561. Exact claim-level agreement between the judges is 94\% for ToolDerive and BRIA (280 claim-level comparisons, $\kappa=0.90$) and 88\% for MCP-Zero (152 claim-level comparisons, $\kappa=0.81$). Paired MCP-Atlas intervals use 10,000 task-level bootstrap resamples (seed 268).

Table~\ref{tab:atlas_resources} reports resource use averaged over the 49 evaluation tasks. ToolDerive uses fewer retrievals than either baseline, while its model-request count falls between those of MCP-Zero and BRIA.

\begin{table}[htbp]\centering\small
\caption{MCP-Atlas resource use per task on the 49-task evaluation subset (means over tasks).}\label{tab:atlas_resources}
\begin{tabular}{@{}lrrr@{}}\toprule
Method & Retrievals & Tool calls & Model requests\\\midrule
ToolDerive & 3.10 & 11.59 & 23.98\\
MCP-Zero (official code) & 6.35 & 7.45 & 15.29\\
BRIA (released code) & 4.86 & 12.65 & 28.06\\
\bottomrule\end{tabular}\end{table}

\section{Acquisition-policy evaluation}\label{app:policies}
All six acquisition policies are evaluated on the same 321 execution states from 63 PlanBench-XL tasks using a common retrieval pool. The soft-frontier-guidance and explicit-frontier-instruction queries were originally generated using the PlanBench-only index and subsequently evaluated against the common retrieval pool. The five writer-based policies obtain the target and query through an additional model request, whereas the execution-grounded controller computes both in code.

Of the 321 execution states, 316 contain one eligible unmet requirement and five contain multiple eligible requirements. In the policy-ladder experiment, frontier membership is determined by exact matching after label normalization. The fixed-template replay additionally applies cached-label alias resolution, resulting in 260 on-frontier original writer targets among the 319 matched states.

\begin{table}[htbp]\centering\small
\caption{Common-pool acquisition-policy comparison on 321 execution states from 63 PlanBench-XL tasks using top-50 retrieval. ToolDerive selects targets from the eligible frontier by construction.}\label{tab:policy_ladder}
\begin{tabular}{@{}lrrl@{}}\toprule Policy & \shortstack{Decision-equal\\gain} & \shortstack{Task-equal\\gain} & \shortstack{On-frontier\\targets}\\\midrule
Free-form request & 0.2617 & 0.2664 & 47/321\\ Unmet-input inference & 0.2430 & 0.2601 & 53/321\\ Frontier-exposed choice & 0.2741 & 0.2825 & 64/321\\ Soft frontier guidance & 0.2928 & 0.3071 & 86/321\\ Explicit frontier instruction & 0.4953 & 0.5381 & 246/321\\ Execution-grounded controller & 0.6386 & 0.6907 & By construction\\\bottomrule\end{tabular}\end{table}

Explicit frontier instruction improves task-equal route gain over soft frontier guidance by 0.2310 (nominal 95\% CI [0.1320,0.3362]).

\textbf{Persistence across model settings.} We evaluate four additional settings: gpt-6-luna at low and high effort, gpt-6-sol at high effort, and Gemini~3.1 Flash-Lite at medium effort, with one generation per state and policy. Across these settings, the numbers of on-frontier targets out of 321 decisions range from 34--50 for free-form requests, 29--56 for unmet-input inference, and 32--63 for frontier-exposed discretionary choice. The separate maximum-effort run gives 47, 53, and 64, respectively. Across all evaluated settings, frontier-exposed discretionary choice selects an off-frontier target in at least 257 of 321 decisions.

\section{Retrieval replay and sensitivity}\label{app:native}
Retrieval replay uses \texttt{Qwen/Qwen3-Embedding-0.6B} (revision \nolinkurl{97b0c614be4d77ee51c0cef4e5f07c00f9eb65b3}), archived document embeddings, normalized float32 query embeddings and stable descending cosine-similarity rankings. The query is \texttt{tool that returns \{kind\}}; the instruction is \texttt{Given a description of a needed capability or data item,}\newline\texttt{retrieve the tool documents that provide it}. Of the 321 writer proposals, 306 were resolved through exact label matching and 15 through longest-prefix matching against cached labels, without using reference routes. The 65 canonical targets and matching rules were fixed before scoring. Two states remain unmatched, leaving 319 states for the replay experiment. All 59 replacement states have a single eligible frontier kind. Matching is performed at the observed execution state using held-value availability, visible reliable-producer availability and replacement frequency, rather than catalog-wide target statistics. Among the 59 replacement states, the execution-derived target outperforms the matched alternative in 39, ties in 20 and loses none.
\begin{table}[htbp]\centering\small
\caption{Depth sensitivity and equal-new-document sensitivity (task-equal gains; nominal intervals). Top-50 is the principal retrieval configuration. Standard top-$k$ uses stable raw rankings; the unseen-document setting removes previously surfaced IDs before selecting $b$ documents.}\label{tab:depth_novel}
\begin{tabular}{@{}lrrrrrl@{}}\toprule \shortstack{Retrieval\\setting} & Depth & \shortstack{Original\\writer target} & \shortstack{Matched\\alternative} & \shortstack{Execution-derived\\target} & \shortstack{Execution-derived\\minus matched} & 95\% interval\\\midrule
Standard top-$k$ & 1 & 0.0000 & 0.0000 & 0.0000 & 0.0000 & $[0.0000,0.0000]$\\
& 5 & 0.1135 & 0.1135 & 0.1294 & 0.0159 & $[0.0053,0.0291]$\\
& 10 & 0.1463 & 0.1569 & 0.1688 & 0.0119 & $[-0.0026,0.0278]$\\
& 20 & 0.3053 & 0.3106 & 0.3751 & 0.0646 & $[0.0362,0.0950]$\\
& 50 & 0.5225 & 0.5288 & 0.6677 & 0.1389 & $[0.0905,0.1921]$\\
& 80 & 0.5907 & 0.6024 & 0.7392 & 0.1368 & $[0.0868,0.1913]$\\
& 100 & 0.6495 & 0.6585 & 0.8058 & 0.1474 & $[0.0929,0.2085]$\\\midrule
Unseen only & 5 & 0.1521 & 0.1495 & 0.1680 & 0.0185 & $[0.0079,0.0317]$\\
& 10 & 0.2127 & 0.2206 & 0.2352 & 0.0146 & $[0.0000,0.0317]$\\
& 20 & 0.3593 & 0.3619 & 0.4426 & 0.0807 & $[0.0476,0.1177]$\\
& 35 & 0.4386 & 0.4397 & 0.5238 & 0.0841 & $[0.0513,0.1209]$\\
& 50 & 0.5907 & 0.5892 & 0.7312 & 0.1421 & $[0.0944,0.1960]$\\\bottomrule\end{tabular}\end{table}
Confidence intervals use 10,000 task-level bootstrap resamples with replacement, with task IDs sorted before sampling and the random seed reset for each contrast. Seed 20261121 covers raw-depth results, Table~\ref{tab:target_replay}, and the paired acquisition-policy contrast in Appendix~\ref{app:policies}; seed 20261122 covers equal-new-document, crossed, and alignment analyses. Retrieval-depth sensitivity uses prefixes of stable top-100 rankings. The equal-new-document control excludes previously surfaced document IDs before selecting the specified number of documents. At $b=50$, the execution-derived target improves task-equal route gain over the original writer target by $0.1405$ (nominal 95\% CI $[0.0915,0.1952]$).

\section{Supplementary state-alignment controls}\label{app:challenge}
These analyses reuse the recorded execution states, archived targets and retrieval rankings described in Appendix~\ref{app:native}.

For query $j$ and execution state $s$, let $M_{sj}=\Delta(s,q_j)$ denote the one-step route gain. We compute the additive-adjusted residual as
\begin{equation}M'_{sj}=M_{sj}-\overline M_{s\cdot}-\overline M_{\cdot j}+\overline M_{\cdot\cdot}.\end{equation}
The row and column means are equally weighted. This residual provides a descriptive measure of state--query interaction after accounting for additive state and query effects.

We additionally compare the current execution-derived target with the immediately preceding execution-derived target, retaining 62 transitions with unchanged target labels in the full temporal comparison. Table~\ref{tab:alignment_ext} reports the temporal-alignment and crossed-residual contrasts. Confidence intervals follow the task-level bootstrap procedure described in Appendix~\ref{app:native}.
\begin{table}[htbp]\centering\small
\caption{Supplementary state-alignment controls. Differences are task-equal route gains with nominal 95\% confidence intervals.}\label{tab:alignment_ext}
\begin{tabular}{@{}lrr@{}}\toprule Comparison (states/tasks) & Difference & 95\% interval\\\midrule
\shortstack[l]{Current execution-derived target -- previous\\execution-derived target (255/62)} & 0.4642 & $[0.4005,0.5266]$\\
Changed target only (193/61) & 0.6153 & $[0.5374,0.6896]$\\
\shortstack[l]{Execution-derived-versus-matched crossed\\residual (319/63)} & 0.0263 & $[0.0083,0.0457]$\\
\shortstack[l]{Execution-derived-versus-original crossed\\residual (319/63)} & 0.0344 & $[0.0112,0.0572]$\\\bottomrule\end{tabular}\end{table}

\newcommand{\PromptCallsChecked}{12{,}666}
\section{Prompts}\label{app:prompts}
The following templates were fixed during evaluation and cover semantic grounding, interface interpretation, value validation, exploration and recovery. Each request includes an omitted one-line type tag. Template consistency was verified across \PromptCallsChecked{} successful model calls in two medium-effort runs on BRIA's task cohort, the no-overview control and 50 new maximum-effort episodes. Domain context and planner continuation are described in Appendix~\ref{app:reproducibility}.

\subsection{Common preamble}
{\scriptsize
\begin{verbatim}
You are the decision function of an agent that works in a simulated environment. The tools, tool results
  and files described in the prompt belong to that environment: you use them only by writing the action
  that the prompt asks for. Do not run shell commands, do not read or write real files and do not use
  web search yourself. Answer from the prompt alone and output only what is asked.
\end{verbatim}}

\subsection{Goal grounding}
Role: classifies tasks and extracts values, goals and sources. Placeholders: none.
{\scriptsize
\begin{verbatim}
You prepare a tool-using agent. Read the task and return JSON only.
{"task_type":"chain"|"explore",
 "values":[{"value":"<exact string copied from the task: an identifier, name, number, date, path or
   literal>","kind":"<1-4 words: what this value IS, e.g. 'ticket id'>"}],
 "goals":[{"label":"<1-4 words: the KIND of the thing that must be found>","text":"<one sentence:
   exactly what the final answer must state>"}],
 "sources":["<'explore' tasks only (an empty list for 'chain'): each data source or system the task
   refers to, in the task's own words, e.g. 'a local file', 'a database', 'a website'; at most 4>"],
 "notes":"<constraints such as units, rounding, date ranges, or empty>"}
task_type = "chain" when the task gives identifier-like values and asks for ONE requested value that
  must be looked up through a sequence of records (each tool takes the identifiers produced by another
  tool); "explore" when it asks to search, analyse or compute over data (files, databases, documents,
  the web), has several parts, or gives no identifiers.
Copy values exactly; include only values that appear in the task; never invent values; at most 6 goals
  (one for a single question).
\end{verbatim}}

\subsection{Interface reading}
Role: extracts tool reliability, input kinds and result kind. Placeholders: \{tools\}, \{vocab\}.
{\scriptsize
\begin{verbatim}
You read tool documents for an agent that must chain tools. For EACH numbered tool write ONE line, in
  the same order, no JSON and no other text:
<n>|<reason or ->|<parameter>:<kind>, <parameter>:<kind>?, ...|<result kind>|<what it does, at most 6
  words>
- Field 2: write - for a normal tool. Write 2-6 words ONLY IF the tool's OWN description warns that the
  tool, or the value it returns, should not be relied on (whatever the reason). For such a tool STOP
  after field 2 (no more fields).
- Field 3: every parameter with the KIND of value it takes (decide from the parameter description and
  the tool description, not from the parameter name); put ? after the kind if the parameter is optional.
- Field 4: the kind of the single main value the tool returns (empty if none).
- Kind labels: 1-4 lowercase words naming what the value IS (e.g. 'invoice id', 'appointment time',
  'file path'). REUSE a label from the vocabulary whenever the value is the same kind of thing (same
  record type, same field, same stage); different record types or fields get DIFFERENT labels (e.g.
  'booking id' vs 'booking payment id', 'invoice id' vs 'invoice line id', 'draft report id' vs 'report
  id'). A qualifier in the description that changes what the value is also makes a DIFFERENT kind; keep
  the qualifier in the label.
KIND VOCABULARY SO FAR: {vocab}
TOOLS:
{tools}
\end{verbatim}}

\subsection{Kind merging}
Role: groups labels for the same value kind. Placeholder: \{labels\}.
{\scriptsize
\begin{verbatim}
Below are the kind labels an agent has used for the values that tools take and return, each with an
  example description. Some labels name the SAME kind of value in different words (same record type AND
  same field). Return the groups of labels that are the same kind; leave everything else out. Be strict:
  a related but different record or field is NOT the same (e.g. 'booking id' vs 'booking payment id',
  'invoice id' vs 'invoice line id', 'report status' vs 'draft report status', 'report id' vs 'draft
  report id'); a value that differs only in wording IS the same (e.g. 'invoice id' vs 'invoice record
  id', 'user id' vs 'user account id').
Every label below was put next to labels that look similar, so most of them are NOT the same kind:
  return a group only when you are sure; do not pair labels just because they are neighbours in the
  list; an empty list is a normal answer.
Return JSON only: {"groups":[["<label>","<label>"],...]}
LABELS (label: example):
{labels}
\end{verbatim}}

\subsection{Goal kind}
Role: maps the task's requested output to a kind label. Placeholders: \{goal\_text\}, \{labels\}, \{task\}.
{\scriptsize
\begin{verbatim}
The task asks for the following final answer: {goal_text}
TASK: {task}
These are the kinds of values that the retrieved tools return (label: example descriptions):
{labels}
Which label is exactly the kind of value the task asks for? Judge by meaning: the task may word it
  differently from the tool documents (e.g. 'type' vs 'category', 'time' vs 'timestamp'); do NOT pick a
  related but different field. Return JSON only: {"label":"<a label from the list>" or null,"why":"<=15
  words"}
\end{verbatim}}

\subsection{Alias check}
Role: checks whether a needed kind matches a held or produced value. Placeholders: \{cands\}, \{need\_ex\}, \{need\}.
{\scriptsize
\begin{verbatim}
An agent needs a value of the kind '{need}' as the input of a tool. Description of that input: {need_ex}
These kinds of values are already produced by tools it knows or held (label: description):
{cands}
Is one of them EXACTLY the same kind of value as '{need}': the same record and the same field, only
  worded differently (e.g. 'invoice id' and 'bill id')? A related but different record or field is NOT
  the same (e.g. 'invoice id' and 'invoice line id', 'order status' and 'order id', 'default address'
  and 'address'). Answer null when unsure.
Return JSON only: {"label":"<one of the labels above>" or null,"why":"<=12 words"}
\end{verbatim}}

\subsection{Value check}
Role: validates returned-value shape and whether it is the requested field. Placeholders: \{desc\}, \{goal\_text\}, \{name\}, \{out\}, \{task\}, \{value\}.
{\scriptsize
\begin{verbatim}
TASK: {task}
The task asks for: {goal_text}
A tool named {name} (description: "{desc}") was called and returned: {value}
Answer two questions.
(1) shape: is the value a plausible real value of the kind '{out}' (right type and shape; not an error,
  placeholder, empty value, sentinel such as -1 or [], or a sentence)?
(2) exact: the earlier steps already followed the chain of records from the task's entities to this
  tool's input, so do NOT judge whether the tool's input matches the entities named in the task. Judge
  only what the tool RETURNS, going by its own description: is it the requested field itself (the actual
  recorded value)? Answer false only if the description says it returns something other than the actual
  recorded value of the requested field (for example a provisional version of that field, or a different
  field than the one the task asks for).
Return JSON only: {"shape":true|false,"exact":true|false,"why":"<=15 words"}
\end{verbatim}}

\subsection{Planner}
Role: chooses the next action for exploration or stalled typed tasks. Placeholders: \{domain\}, \{guard\}, \{hidden\}, \{index\}, \{items\}, \{learned\}, \{log\}, \{task\}, \{tools\}, \{values\}.
{\scriptsize
\begin{verbatim}
You are the planner of a tool-using agent. Decide the NEXT action. Tool results are the only trustworthy
  evidence; answer only from values you observed.
TASK:
{task}
{domain}ITEMS the final answer must state (mark them done as evidence arrives):
{items}
VALUES HELD (from the task and from tool results):
{values}
TOOLS you can call now (required parameters marked *; unreliable tools are hidden):
{tools}
{hidden}WHAT YOU HAVE LEARNED SO FAR (your own notes, oldest first):
{learned}
CALLS AND RETRIEVALS SO FAR (id: tool(arguments) -> start of the result):
{index}
LATEST OBSERVATIONS (in full):
{log}
{guard}Rules: act before you retrieve - if a listed tool can advance an open item with supported
  arguments, call it. When the task names a data source (a file or folder, a database, a repository, a
  website, a knowledge base), first LIST or SEARCH it with a listing, search or read tool to see what
  exists (names of databases, collections, directories, files, schemas, a few sample records); never
  guess names. Retrieve a tool only when no listed tool can advance an item, and describe ONE capability
  you still need (input -> output), different from earlier queries; do not retrieve more than three
  times in a row without calling a tool. An error or a timeout is not an answer: repeat the call once or
  twice, or use another tool. A field may be named differently from the question (two names for the same
  field): compare its sample VALUES with what the question asks for and, when they match, use it and
  state that assumption. Do not give up after one failed or empty lookup: try another tool, other
  arguments or another source. Pass argument values exactly as observed or as the task states them. A
  call that is REFUSED means its inputs were not accepted (a held value is not the kind of input that
  tool needs): never repeat it with the same value; if calls keep being refused, retrieve a different
  tool or answer with what you have. When every item has evidence, answer; when the data has no exact
  match, answer with the best supported result and say what you assumed.
Return JSON only: {"thought":"<=40 words","note":"<what the last observation taught you, <=40 words, or
  empty>","done":["<item ids that now have evidence>"],"blocked":["<item ids that cannot be answered,
  with a reason in 'note'>"],"action":"call"|"retrieve"|"answer","tool":"<exact tool
  name>","args":{...},"query":"<capability to retrieve>"}
\end{verbatim}}

\subsection{Answer composition}
Role: composes the evidence-based final answer. Placeholders: \{evidence\}, \{items\}, \{task\}.
{\scriptsize
\begin{verbatim}
Write the final answer of a tool-using agent from its evidence.
TASK:
{task}
ITEMS (state every one explicitly): {items}
NOTES AND OBSERVATIONS (the only evidence; o-ids are observation ids):
{evidence}
Write the answer: for EVERY item give the requested value exactly as observed (keep the units, rounding
  and formats the task asks for) and name the key facts it rests on (the matching record, file, date,
  name or number); if an item could not be established say so and give the best supported partial
  result. Work from the VERBATIM result text above, not from earlier notes: when you count, sum,
  average, rank or compare, go through the matching rows yourself and do the arithmetic; where a note
  and the rows disagree, trust the rows. Put each figure in a sentence that also says what it measures
  and the scope the question gave (entity, period, filters, units). Name each record or source you rely
  on together with the identifying details that the evidence shows (title, author, journal or publisher,
  date, file or table name, where it was found). Do not invent values. Return JSON only:
  {"answer":"<final answer text>"}
\end{verbatim}}

\subsection{Refusal culprit}
Role: identifies a likely mislabelled value after two refusals. Placeholders: \{fn\}, \{tool\}, \{values\}.
{\scriptsize
\begin{verbatim}
A tool call was refused: its inputs were not accepted. Two different tools refused the same values, so
  at least one of them is probably not what its label says. Each value is shown with the label we gave
  it and the tool that returned it.
CALL: {tool} - {fn}
VALUES:
{values}
Which ONE value is most likely wrong for its label (for example a value that belongs to another kind of
  thing, such as a name where a number is expected)? Answer null when you cannot tell.
Return JSON only: {"value_id":"<id>" or null,"why":"<=15 words"}
\end{verbatim}}

\subsection{Messages added to the planner prompt}\label{app:prompts-planner}
The controller fills a planner-prompt slot with these messages. \texttt{\{expression\}} denotes a code-computed value; [text if condition] is included only when its condition holds. Off switchable variants are omitted.
{\scriptsize
\begin{verbatim}
STUCK: your last steps brought no new information. Decide now: answer with the best supported result
  (state your assumptions), or make a call you have never made (another tool or other arguments), or
  retrieve a capability you have not asked for yet.

GUARD: you answered but items {open_items} have no evidence yet. Work on them (or mark them blocked with
  a reason).

GUARD: items {[it['id'] for it in gave_up]} were marked blocked after only {self.stats['executed']} tool
  calls with {n_tools} different tools. Blocked is allowed only after at least three different tools or
  sources were tried for the item and each failed or returned nothing relevant. Name the tool you will
  try next (listing, search and read tools are cheap) or retrieve a capability you have not asked for
  yet.

GUARD: tool '{name}' is not among the retrieved tools; use an exact name from the list or retrieve.

GUARD: '{name}' is marked unreliable by its own description; use another tool.

GUARD: you already made exactly this call ({prev[-1]['oid']})[; it failed three times if
  prev[-1]['err']]. Its result was:
{prev[-1]['text'][:1200]}
Use that result, or change the call (another tool or other arguments).

GUARD: no retrievals left or empty query; use the listed tools.

GUARD: you retrieved three times in a row. Call one of the listed tools first (a listing, search or read
  tool shows what exists), then retrieve again if you still need a capability.

GUARD: that query is almost the same as an earlier one ('{prev[-12:][int(sims.argmax())][:80]}'). Ask
  for a DIFFERENT capability (another input or output), or use the listed tools.

GUARD: return one JSON object with action call, retrieve or answer.
\end{verbatim}}

\subsection{Retrieval queries}\label{app:queries}
Typed queries are built from state; during planner continuation, state-derived queries may replace planner requests. Query forms and logged reason labels:
{\scriptsize
\begin{verbatim}
[task]  {ep.prompt}
[src {src[:30]}]  tool that lists, reads or searches {src}
[fwd0 {h}]  Given `{h}`, this looks up and returns the linked record
[bwd {k}]
  If near is nonempty:
    tool that takes {' and '.join(near)} and returns {k}
  Otherwise:
    tool that returns {k}
  Retry forms:
    tool that returns {k}
    tool that returns {k}: {d_}
[fwd {fk}]  tool that takes {fk} as input
[plan]  (the planner's own free-text capability request, JSON field 'query')
[{why}]  tool that returns {d}
\end{verbatim}}

When optional planner continuation is enabled on typed tasks, an eligible planner retrieval request is replaced by a query concatenating the two seen tool documents (usable, hidden or failed) whose embeddings are closest to the description of the next open need. Needs are ordered by regression depth, then closeness to held kinds; each need is served once, and each document is used at most once as an example. If no open need or example remains, the planner's request is executed unchanged.
\subsection{Typed execution and semantic reconciliation}\label{app:scope}
Tools without an identified output kind remain available to the planner but are excluded as producers from the dependency model. Secondary outputs are not represented. Tasks classified as exploration bypass typed execution and, after initial retrieval, use model-directed planning and retrieval.

Kind reconciliation combines vocabulary merging with execution-conditioned alias repair. When two different tools refuse the same value, a model request identifies the likely mislabelled value, if possible. The controller splits only that value's kind and updates the corresponding producer relation. Unresolved equivalences remain explicit in the dependency model and are handled through bounded producer retrieval (two producer queries per kind) and planner recovery. Appendix~\ref{app:reproducibility} reports unresolved label equivalences and kind splits.

\subsection{Implementation hyperparameters}\label{app:hyper}
Each query is charged to its selected kind under the per-kind retry rule. A kind whose retries are exhausted without a usable producer may be marked dead. The frozen implementation settings are as follows.

\begin{center}
\small
\begin{tabular}{@{}lr@{}}
\toprule
Parameter & Value\\
\midrule
Maximum retrievals per task & 20\\
Maximum tool calls per task & 100\\
Maximum producer queries per kind & 2\\
Planner retrieval reserve after typed search & 5\\
Maximum forward retrievals after start kinds & 4\\
Maximum exploratory calls revealing a new kind & 8\\
Maximum early forward calls & 5\\
Cosine similarity threshold for entering label merging (strictly above) & 0.62\\
Maximum initial goals & 6\\
Maximum initial sources & 4\\
Documents shown per planner search & 5\\
Result characters retained in the call index & 400\\
Planner steps per phase & 60\\
Second-pass steps after an audit gap & 12\\
\bottomrule
\end{tabular}
\end{center}

The no-call typed-value screen rejects empty values, \texttt{[]}, \texttt{\{\}}, null, \texttt{-1}, \texttt{N/A}, strings beginning \texttt{error}, fewer than two alphanumeric characters, and strings longer than 80 characters that contain spaces.
\end{document}